%% file: main.tex
\documentclass{article}

\usepackage[T1]{fontenc}
\usepackage{iclr2027_conference,times}
\input{math_commands.tex}

\usepackage{amsmath,amssymb}
\usepackage{booktabs}
\usepackage{longtable}
\usepackage{float}
\usepackage{placeins}
\usepackage{graphicx}
\usepackage{microtype}
\usepackage{xcolor}
\usepackage{colortbl}
\usepackage{xspace}
\usepackage{tabularx}
\usepackage{multirow}
\usepackage{hyperref}
\usepackage{url}

\newcommand{\method}{\textsc{NOVA}\xspace}

\definecolor{MethodRow}{HTML}{E8F3F0}
\definecolor{NormalRow}{HTML}{F3F5F7}
\definecolor{EvidenceRow}{HTML}{E8F3F6}
\definecolor{DatasetBand}{HTML}{EDF3F7}
\definecolor{GainCell}{HTML}{E3F3EF}
\definecolor{GainText}{HTML}{17796F}

\title{From Variation to Violation: Learning\\3D Anomaly Shapes from Normal Surfaces}

\author{Liming Liu$^{1}$ \quad Lianbo Ma$^{1}$\thanks{Corresponding author: Lianbo Ma.} \quad Kaifang Long$^{1}$ \quad Guoyang Xie$^{2}$\\
\normalfont $^{1}$Northeastern University, China \qquad $^{2}$CATL, China\\
\normalfont\footnotesize \href{mailto:liuliming@stumail.neu.edu.cn}{liuliming@stumail.neu.edu.cn}\quad \href{mailto:malb@swc.neu.edu.cn}{malb@swc.neu.edu.cn}\quad \href{mailto:kaifanglong@163.com}{kaifanglong@163.com}\quad \href{mailto:guoyang.xie@ieee.org}{guoyang.xie@ieee.org}}
\iclrfinalcopy
\hypersetup{hidelinks,pdftitle={From Variation to Violation: Learning 3D Anomaly Shapes from Normal Surfaces},pdfauthor={Liming Liu, Lianbo Ma, Kaifang Long, Guoyang Xie}}
\begin{document}
\lhead{Accepted at ICLR 2027}
\raggedbottom
\maketitle

\input{sections/00_abstract}
\input{sections/01_introduction}
\input{sections/02_related_work}
\input{sections/03_method}
\input{sections/04_experiments}
\input{sections/05_results}

\FloatBarrier
\input{sections/07_conclusion}

\input{sections/08_statements}

\clearpage
\bibliography{references}
\bibliographystyle{iclr2027_conference}

\clearpage
\appendix
\numberwithin{equation}{section}
\input{sections/appendix}

\input{sections/appendix_discussion}

\end{document}

%% file: math_commands.tex
\usepackage{amsmath,amsfonts,bm}

\def\eqref#1{equation~\ref{#1}}

\def\1{\bm{1}}

\DeclareMathAlphabet{\mathsfit}{\encodingdefault}{\sfdefault}{m}{sl}
\SetMathAlphabet{\mathsfit}{bold}{\encodingdefault}{\sfdefault}{bx}{n}

%% file: sections/00_abstract.tex
\begin{abstract}
Existing 3D point cloud anomaly synthesis methods largely rely on hand-crafted deformation operators or predefined anomaly morphologies, limiting the diversity of synthesized anomalies. We observe that local changes such as bulges and depressions can also occur naturally across normal instances, and may become anomalous when they become stronger than what is normally observed. Based on this observation, we propose NOVA, a variation-driven framework for 3D anomaly synthesis and detection. NOVA uses local surface differences among aligned normal instances as deformation patterns and strengthens them beyond normal variation to create pseudo-anomalies. For detection, a normal-geometry branch first learns how much and in which directions normal surfaces vary, and is then frozen. Using its geometric features and reference-matching statistics, an anomaly-scoring branch learns from paired normal and deformed samples to assign higher scores to the same points after deformation. The resulting scores support anomaly detection and localization. Experiments confirm more diverse synthesized anomaly patterns. The normal-geometry branch alone surpasses the best published O-AUROC and P-AUROC results on both datasets using only normal training data. Supervision from 32 pseudo-anomalies per category further improves performance, raising P-AUROC from 92.68\% to 95.99\% on Real3D-AD and from 96.94\% to 97.16\% on Anomaly-ShapeNet. The resulting framework achieves O-AUROC scores of 91.28\% and 96.37\%, respectively. Code: \url{https://github.com/keepkeen/NOVA}.

\end{abstract}

%% file: sections/01_introduction.tex
\section{Introduction}
3D anomaly detection (3D-AD) aims to identify anomalous objects and localize geometric irregularities on their surfaces. In industrial inspection, anomalous samples vary widely and are costly to collect, so training often relies on a small number of normal objects. Existing methods learn normal geometry through feature matching or reconstruction and detect deviations at test time \citep{liu2023real3dad,bergmann2023descriptors,wu2026aard}. The core difficulty is to separate a geometric anomaly from the shape and acquisition variation already present among normal objects.

\textbf{Limitation of existing synthesis.}
Recent studies provide supervision by synthesizing pseudo-anomalies through patch-wise geometric perturbations \citep{zhou2024r3dad}, surface-normal-guided point displacements \citep{ye2025po3ad}, multiple anomaly types and scales \citep{hoang2026vote3dad,lv2026mad3d,kang2026hppf}, physics-inspired deformation functions \citep{ning2026pa3ad}, and modular parameterized geometric deformations \citep{balapour2026af3ad}. These methods adapt the generated anomalies to local geometry. For displacement-based synthesis, however, predefined deformation functions largely determine how the local surface changes---for example, where it rises or dips and how the relative displacement varies across the region. Such designs therefore require explicit deformation specification and restrict synthesized anomalies to predefined deformation families. More importantly, they do not directly use variations among normal instances to determine how local surfaces naturally change and how strong such changes can normally be.

\begin{figure*}[t]
  \centering
  \includegraphics[width=\textwidth]{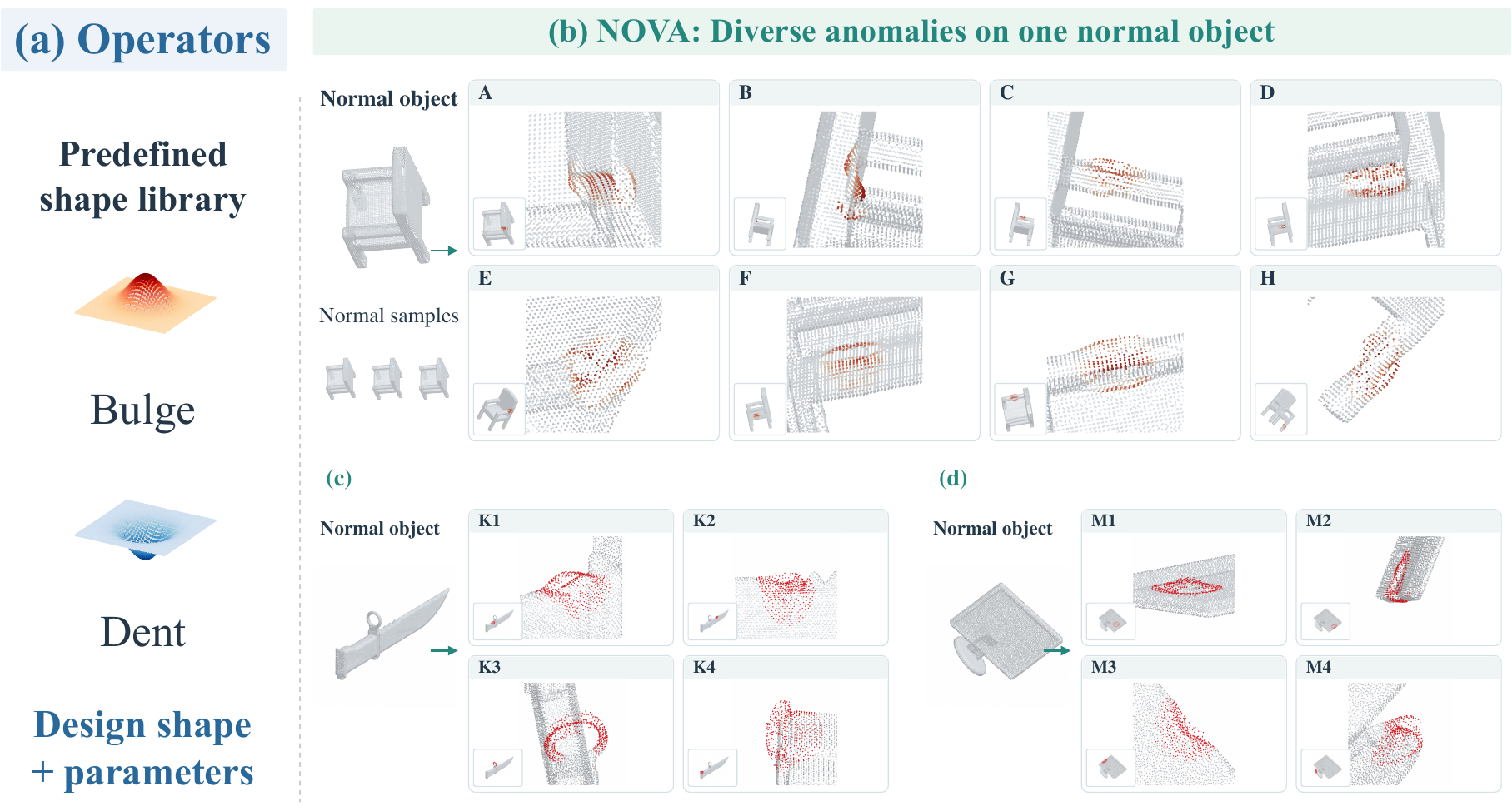}
  \caption{\textbf{Conceptual comparison of predefined anomaly synthesis and NOVA.} (a) Operator-designed shapes and parameters. (b--d) NOVA examples on a chair, knife, and monitor, with one fixed normal object per group. Insets locate each deformation. Warm colors in (b) show displacement magnitude on a shared scale; red in (c,d) marks displaced points.}
  \label{fig:contribution}
\end{figure*}

\textbf{Motivation.} For local geometric anomalies, normal and abnormal surfaces can differ mainly in the degree of a surface change: slight surface undulations may be normal, whereas an excessive local bulge or depression may indicate an anomaly. Local shape differences already present among aligned normal objects therefore offer a natural starting point for synthesis. NOVA draws deformation patterns from these differences and strengthens them locally, using the amplitudes observed in normal samples as a reference, to generate pseudo-anomalies for training. Normal data thus provide both a source of deformation shapes and a reference scale for constructing changes beyond the observed normal variation (Figure~\ref{fig:contribution}).

\textbf{From variation modeling to anomaly detection.} The same view also motivates separating normal modeling from synthetic anomaly supervision. Normal samples first reveal how much and in which directions local geometry can vary. Since our synthesis preserves point correspondence, paired normal and deformed samples then provide direct supervision on how anomaly scores should increase when these variations are strengthened. This motivates learning geometric features from normal samples first, then using paired synthetic anomalies to learn how these features should translate into anomaly scores.

We introduce \textbf{NOVA} (\textbf{NO}rmal-\textbf{VA}riation-driven anomaly synthesis), which uses variation among normal surfaces to guide both anomaly synthesis and detection. For synthesis, NOVA extracts local deformation patterns from differences between aligned normal objects and strengthens them relative to normal variation. For detection, a frozen normal-geometry branch provides geometric features and reference-matching statistics to an anomaly-scoring branch trained on paired normal and deformed samples. At inference, this branch produces point scores for localization, and their maximum gives the object-level anomaly score. Only the query object and normal references are required. Experiments show that NOVA produces more diverse anomaly patterns than predefined synthesis methods. Notably, the normal-geometry branch alone, trained without synthetic anomaly supervision, already surpasses the best published object- and point-level AUROC results on both benchmarks. Adding synthetic supervision further improves point-level detection, leading to state-of-the-art detection and localization performance. Our contributions are as follows.
\begin{itemize}
  \item \textbf{Variation-driven pseudo-anomaly synthesis.} NOVA draws local deformation patterns from surface differences between aligned normal objects, generating pseudo-anomalies of many shapes from anomaly-free training data without designing a separate shape for each anomaly. NOVA can generate at most eight distinct anomaly morphologies on a single normal object without designing a separate deformation operator for each morphology.
  \item \textbf{Paired anomaly detection.} To learn from synthetic anomalies while preserving the geometry learned from normal samples, we train an anomaly-scoring branch on frozen geometric features. Pointwise comparisons between normal samples and their deformed counterparts teach the branch to assign higher scores to introduced deformations. With 32 pseudo-anomalies per category, P-AUROC rises from 92.68\% to 95.99\% on Real3D-AD and from 96.94\% to 97.16\% on Anomaly-ShapeNet compared with normal-only detection. O-AUROC reaches 91.28\% and 96.37\%, respectively.
\end{itemize}

%% file: sections/02_related_work.tex
\section{Related Work}

\paragraph{3D point-cloud anomaly detection.}
Point-cloud anomaly detection includes feature comparison, reconstruction, and discrimination between normal and synthesized samples. Feature-based methods compare geometric descriptors or learned representations using normal-reference matching \citep{horwitz2023btf,liu2023real3dad,yu2025reg2inv} or student--teacher disagreement \citep{bergmann2023descriptors}. Further work addresses internal structure, subtle surface anomalies, and multi-category detection \citep{liang2025ismp,cheng2026simple3d,kim2026sedir}. Reconstruction methods recover normal geometry through diffusion or continuous surface representations and localize anomalies from reconstruction discrepancies \citep{zhou2024r3dad,zheng2025pasdf,wu2026aard}. Across these detection strategies, synthetic anomalies can provide training supervision.

\paragraph{Anomaly synthesis for detector training.}
Synthetic supervision uses image or feature perturbations \citep{li2021cutpaste,zavrtanik2021draem,liu2023simplenet} and depth-based anomaly simulation \citep{zavrtanik2024keep}. Point-cloud methods similarly alter geometry or features. Geometric generators use local patch perturbations and normal-guided displacements \citep{zhou2024r3dad,ye2025po3ad}, combine multiple anomaly types \citep{hoang2026vote3dad,kang2026hppf,lv2026mad3d}, or adopt physics-inspired and modular parameterized deformations \citep{ning2026pa3ad,balapour2026af3ad}. Feature-space methods perturb selected tokens to supply anomaly supervision \citep{hoang2026featuregen,hoang2026mambafusion}. Although these methods adapt anomaly generation to local geometry, their geometric deformation patterns are largely specified by predefined operators or parameterized deformation families. NOVA derives both local deformation patterns and their strength reference from variations among aligned normal objects. {\color{black}Out-of-distribution detection likewise infers unknowns from known data, either as a pseudo-unknown embedding built from known-class text embeddings in an open-world 2D detector \citep{li2025openworld} or as Perlin-noise perturbations of LiDAR scans \citep{li2026ndp}. The former works in embedding space and is complementary to synthesis in coordinate space; we compare NOVA with the latter in Section~\ref{sec:synthesis_evaluation}.}

For detector training, synthetic samples provide reconstruction or point-offset targets \citep{liang2025dusnet,a2026cm3dad,ye2025po3ad}, support contrastive learning and adaptation before feature matching \citep{zhu2024group3ad,cheng2025glfm}, or supervise classification \citep{zha2026casl} and point--language prompt learning \citep{wang2026plane}. Normal-reference comparison and contrastive learning on normal samples are also explored through comparative attention and Siamese modeling \citep{wu2026aacot}. NOVA differs by separating normal-variation modeling from synthetic anomaly supervision. It first learns how normal surfaces vary using only normal data and keeps this model fixed. Paired normal and deformed samples are then used to train an anomaly-scoring branch to increase the scores of the same points after deformation.

%% file: sections/03_method.tex
\section{Method}
\label{sec:method}

\subsection{Overview}
\label{sec:overview}

\begin{figure*}[!t]
  \centering
  \includegraphics[width=\textwidth]{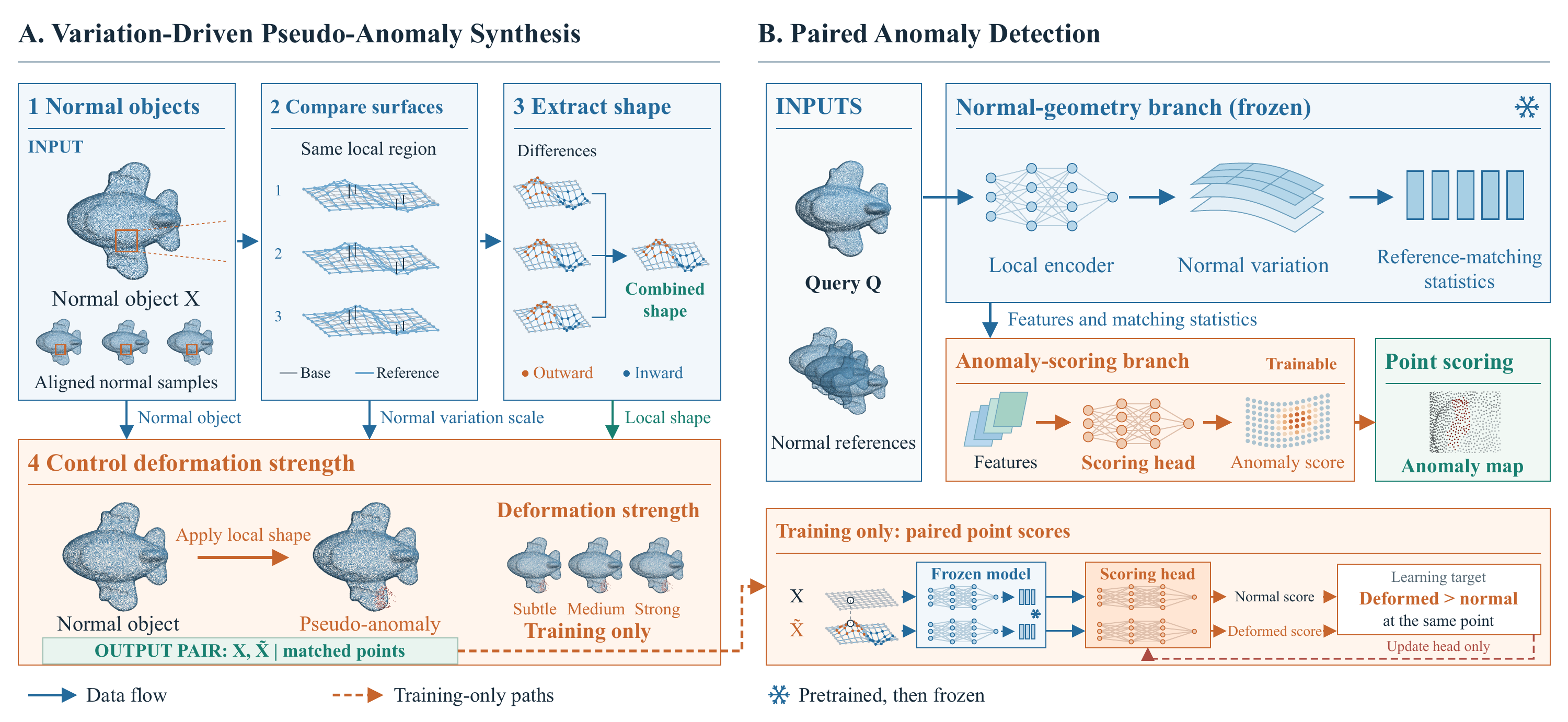}
  \caption{\textbf{Overview of NOVA.} (A) Differences between aligned normal surfaces provide local anomaly shapes, with strength controlled relative to normal variation. (B) The frozen normal-geometry branch supplies features and matching statistics; the anomaly-scoring branch learns to increase point scores after deformation and produces the anomaly map. Orange and red dashed arrows indicate training inputs and updates to the scoring branch, respectively.}
  \label{fig:overview}
\end{figure*}

NOVA uses aligned anomaly-free point clouds for anomaly synthesis and detection (Figure~\ref{fig:overview}). Inter-instance surface differences provide both the spatial patterns of local deformations and an empirical reference for their strength. The detector first learns local geometry and reference-matching statistics from normal samples. With the normal-geometry branch frozen, these features are used to train the anomaly-scoring branch through pointwise comparisons before and after deformation. At inference, the predicted scores are calibrated and spatially aggregated into a point-level anomaly map, whose maximum gives the object-level anomaly score.

\subsection{Variation-Driven Pseudo-Anomaly Synthesis}
\label{sec:synthesis}

NOVA separates a deformation's spatial pattern from its overall amplitude. This separation allows NOVA to preserve the extracted spatial pattern while controlling deformation strength independently. Let $X^s=\{x_i^s\}$ be an anomaly-free source object from category $\mathcal C$, and let $\Omega_c$ be a connected local region around center $c$. The region determines where a deformation is applied; surface differences determine its spatial pattern within that region.

\paragraph{Extracting deformation patterns.}
We compare $X^s$ with $T$ aligned anomaly-free target objects $\{X^t\}_{t=1}^{T}$. For each valid match, we measure the signed offset along the source surface normal to the matched target's tangent plane, expressed in local point-spacing units. We remove a smooth local trend from these offsets and normalize the residuals by their weighted 95th-percentile absolute amplitude, obtaining $\bar h_i^{(t)}$ (Appendix~\ref{app:implementation}).

Let $w_i$ be a boundary-tapering weight. Among points with valid matches to all targets and $w_i>0$, let $\rho_i^{(t)}\in[0,1]$ be the percentile rank of $|w_i\bar h_i^{(t)}|$ for target $t$. We combine the normalized residuals and their ranks as
\begin{equation}
p_i=\frac{w_i}{Z}
\operatorname{sign}\!\left(\sum_{t=1}^{T}\bar h_i^{(t)}\right)
\left(\frac{1}{T}\sum_{t=1}^{T}\rho_i^{(t)}\right).
\label{eq:consensus_profile}
\end{equation}
The pattern is set to zero outside this common valid support. Here $Z$ is the weighted 95th percentile of the absolute numerator, floored at a small $\varepsilon>0$ and evaluated over $\Omega_c$, including zeroed entries. Thus, the summed residuals determine the local sign, the averaged ranks determine the relative magnitude, and $w_i$ tapers the displacement toward the region boundary. The resulting $p_i$ is a dimensionless signed scalar specifying relative displacement along the source surface normal.

\paragraph{Controlling deformation strength.}
To reintroduce an empirical amplitude reference after pattern normalization, we estimate $b_{\mathcal C}$ from surface offsets before trend removal. We first compute the weighted 95th-percentile absolute offset for each source--target region, then take the 99th percentile of these regional amplitudes within category $\mathcal C$. For deformation $e$, a positive increment $\Delta_e$ sets the amplitude coefficient to $b_{\mathcal C}+\Delta_e$ without changing $p_i$. {\color{black}The amplitude coefficient thus has two parts: the reference $b_{\mathcal C}$, computed from normal training data, and the increments $\Delta_e\in\{0.5,1.0,1.5\}$, which are fixed and shared by both datasets. Applying NOVA to a new dataset only requires recomputing $b_{\mathcal C}$ and the point spacing from its normal samples; no anomalous samples are used. Halving or doubling the increments, or setting the outer percentile anywhere from 95 to 99.9, changes P-AP by at most 0.73 points, and one reference for the whole dataset performs on par with per-category references (Appendix~\ref{app:discussion}, Table~\ref{tab:discussionB}).}

\paragraph{Constructing paired samples.}
We apply the scaled pattern along the source surface normals:
\begin{equation}
\widetilde x_i^s=x_i^s+
\kappa_e(b_{\mathcal C}+\Delta_e)\ell_i^s p_i n_i^s.
\label{eq:paired_materialization}
\end{equation}
Here $n_i^s$ is the unit surface normal, $\ell_i^s$ is the local point spacing that converts the dimensionless displacement into coordinate units, and $\kappa_e\in\{-1,+1\}$ preserves or reverses the pattern's sign. Points outside $\Omega_c$ remain unchanged. This construction pairs the normal sample $X=X^s$ with its deformed version $\widetilde X$, preserving point indices. Surface matching, region construction, trend removal, and synthesis settings are detailed in Appendix~\ref{app:implementation}.

\subsection{Paired Anomaly Detection}
\label{sec:detector}

The normal-geometry branch learns from normal samples and is then frozen. Its geometric features and reference-matching statistics provide the inputs to the anomaly-scoring branch, which learns from paired normal and deformed samples.

\paragraph{Normal-geometry branch.}
\label{sec:normal_modeling}
The same displacement magnitude can produce different geometric responses depending on the local surface and displacement direction. We account for normal displacement variation using a covariance predicted from local geometry. For each query point, we find its nearest point in each aligned anomaly-free reference from the same category. A shared local MLP encoder describes the query and reference neighborhoods. A matching network combines these descriptors and their relative geometry to predict a positive-definite covariance $\Sigma_{ir}$. The encoder and covariance predictor are trained on normal samples using a Gaussian-mixture likelihood objective, with references supplying the mixture components (Appendix~\ref{app:detector_details}). On Real3D-AD, we further refine this branch using only normal samples before freezing it (Appendix~\ref{app:normal_continuation}).

Let $d_{ir}$ denote the displacement from query point $i$ to its matched point in reference $r$. The Mahalanobis statistic $d_{ir}^{\top}\Sigma_{ir}^{-1}d_{ir}$ measures this displacement relative to the modeled normal variation, assigning larger values to deviations along directions with lower variability. These statistics, together with local descriptors and reference-agreement features, provide the inputs to the anomaly-scoring branch (Appendix~\ref{app:evidence_architecture}).

\paragraph{Anomaly-scoring branch.}
\label{sec:paired_evidence}
The anomaly-scoring branch uses an MLP head to map frozen local features and reference-matching statistics to a raw pointwise anomaly score $a_i$. We train this head to assign each displaced point a higher score than the same point before deformation, while keeping scores on normal samples near zero.

For a normal sample $X$ and its deformed version $\widetilde X$, define $m_i=\|\widetilde x_i-x_i\|_2/\ell_i$, where $\ell_i$ is the local point spacing in the normal sample. Let $X^{\mathrm{scan}}$ denote a scan-perturbed anomaly-free sample, $\mathbb E_i$ the average over points, and $\operatorname{softplus}(v)=\log(1+e^v)$. With $\varepsilon>0$ a numerical floor, we minimize
\begin{equation}
\begin{aligned}
\mathcal L_{\mathrm{AE}}={}&
\frac{\sum_i m_i\operatorname{softplus}
\!\left(-[a_i(\widetilde X)-a_i(X)]\right)}
{\max\!\left(\sum_i m_i,\varepsilon\right)}
\\[-1pt]
&+\tfrac12\mathbb E_i[a_i(X)^2]
+\tfrac12\mathbb E_i[a_i(X^{\mathrm{scan}})^2].
\end{aligned}
\label{eq:evidence_loss}
\end{equation}
The ranking term gives larger displacements greater weight and unchanged points zero weight. The two squared-score terms apply to normal samples and their scan-perturbed versions. Only the anomaly-scoring head is updated; the encoder and covariance predictor remain frozen.

\subsection{Point and Object Scoring}
\label{sec:inference}

We calibrate the raw point scores using normal samples from each category. Let $q_{95}^A$ and $q_{99}^A$ denote their 95th and 99th percentiles after head training. The calibrated response is
\begin{equation}
E_i = \operatorname{ReLU}\!\left(
\frac{a_i-q_{99}^A}{\max(q_{99}^A-q_{95}^A,\varepsilon)}\right).
\label{eq:evidence_calibration}
\end{equation}
Here $E_i$ retains the positive excess above the normal 99th percentile. Calibration uses clean and scan-perturbed normal samples (Appendix~\ref{app:score_aggregation}).

Let $\mathcal A$ denote two rounds of averaging over 16-point neighborhoods, each including the center point, followed by softplus. We spatially aggregate the calibrated response to obtain the point anomaly map:
\begin{equation}
S_i=\mathcal A(E)_i,
\qquad
S_{\mathrm{obj}}(Q)=\max_{1\leq i\leq |Q|}S_i.
\label{eq:point_object_scoring}
\end{equation}
Here $Q$ is the query cloud and $|Q|$ its number of points. The point anomaly map supports localization, and its maximum gives the object-level anomaly score. Inference requires only the query and its category's anomaly-free references.

%% file: sections/04_experiments.tex
\section{Experiments}
\label{sec:experiments}

We evaluate overall performance, anomaly synthesis, and paired anomaly detection.

\subsection{Experimental Setup}
\label{sec:experimental_setup}

\paragraph{Datasets and metrics.}
We evaluate on all 12 Real3D-AD categories \citep{liu2023real3dad} and the original 40 Anomaly-ShapeNet categories \citep{li2024anomalyshapenet}, using four normal training objects per category. We report object- and point-level AUROC and average precision (O-AUROC, P-AUROC, O-AP, and P-AP), macro-averaged across categories.

\paragraph{Implementation details.}
No real anomalous samples are used for training or calibration; all pseudo-anomalies are synthesized from the normal training objects. Unless otherwise stated, main results use 32 pseudo-anomalies per category on both datasets and are averaged over three head-training seeds, with the normal-geometry model and synthesis pool fixed. Additional training details and registration sensitivity are provided in Appendices~\ref{app:training_settings} and~\ref{app:alignment}.

%% file: sections/05_results.tex
\subsection{Comparison with Existing Methods}
\label{sec:results}
\label{sec:published_comparison}

\paragraph{Quantitative results.}
Table~\ref{tab:sota} compares NOVA with 20 published point-cloud anomaly detection methods, grouped by training supervision and anomaly synthesis. Even without synthetic anomaly supervision, the normal-geometry branch reaches O-/P-AUROC of 88.54\%/92.68\% on Real3D-AD and 96.12\%/96.94\% on Anomaly-ShapeNet, surpassing the best previously published O-/P-AUROC results on both datasets. With 32 pseudo-anomalies per category, NOVA further improves P-AUROC to 95.99\% and 97.16\%, with O-AUROC reaching 91.28\% and 96.37\%, respectively. These means over three head-training seeds are the highest reported values in Table~\ref{tab:sota}.

\begin{table*}[t]
\caption{Published-method comparison of object detection (O) and point localization (P), grouped by anomaly synthesis. NOVA has the highest reported means in all four columns. AUROC (higher is better). The best results are shown in bold, and the second-best results are underlined. Protocol notes are provided in Appendix~\ref{app:published_results}.}
\label{tab:sota}
\centering
\fontsize{7.3}{8.8}\selectfont
\setlength{\tabcolsep}{1pt}
\renewcommand{\arraystretch}{1.05}
\begin{tabularx}{\textwidth}{@{}l>{\hspace{2pt}}l>{\hspace{4pt}\raggedright\arraybackslash}X*{4}{>{\centering\arraybackslash}p{19pt}}@{}}
\toprule
\multirow{2}{*}{\fontsize{8}{9}\selectfont\bfseries Method} & \multirow{2}{*}{\fontsize{8}{9}\selectfont\bfseries Venue} & \multirow{2}{*}{\fontsize{8}{9}\selectfont\bfseries Anomaly synthesis} & \multicolumn{2}{c}{\fontsize{8}{9}\selectfont\bfseries Real3D-AD} & \multicolumn{2}{c}{\fontsize{8}{9}\selectfont\bfseries\shortstack{Anomaly-\\ShapeNet}} \\
\cmidrule(lr){4-5}\cmidrule(l){6-7}
 & & & \textbf{O} & \textbf{P} & \textbf{O} & \textbf{P} \\
\midrule
\rowcolor{NormalRow}
\multicolumn{7}{l}{\textit{Normal-only detection}} \\
PatchCore \citep{roth2022patchcore} & CVPR 2022 & None (normal data only) & 0.594 & 0.620 & 0.562 & 0.577 \\
Reg3D-AD \citep{liu2023real3dad} & NeurIPS 2023 & None (normal data only) & 0.704 & 0.705 & 0.572 & 0.668 \\
IMRNet \citep{li2024anomalyshapenet} & CVPR 2024 & None (normal data only) & 0.725 & -- & 0.661 & 0.650 \\
CPMF \citep{cao2024cpmf} & PR 2024 & None (normal data only) & 0.645 & \underline{0.930} & 0.559 & 0.573 \\
ISMP \citep{liang2025ismp} & AAAI 2025 & None (normal data only) & 0.767 & 0.836 & -- & 0.691 \\
MC3D-AD \citep{cheng2025mc3dad} & IJCAI 2025 & None (normal data only) & 0.782 & 0.768 & 0.842 & 0.748 \\
PASDF \citep{zheng2025pasdf} & ICCV 2025 & None (normal data only) & 0.802 & 0.745 & 0.900 & 0.897 \\
Reg2Inv \citep{yu2025reg2inv} & NeurIPS 2025 & None (normal data only) & 0.780 & 0.878 & 0.861 & 0.882 \\
Simple3D \citep{cheng2026simple3d} & AAAI 2026 & None (normal data only) & 0.804 & 0.923 & 0.860 & 0.929 \\
SeDiR \citep{kim2026sedir} & CVPR 2026 & None (normal data only) & 0.810 & 0.806 & 0.933 & 0.810 \\
\rowcolor{MethodRow}
\method~(Normal-only) & -- & None (normal data only) & \underline{0.885} & 0.927 & \underline{0.961} & \underline{0.969} \\
\midrule
\rowcolor{NormalRow}
\multicolumn{7}{l}{\textit{Rule-based synthesis}} \\
Group3AD \citep{zhu2024group3ad} & ACM MM 2024 & Local Gaussian noise & 0.751 & 0.735 & -- & -- \\
R3D-AD \citep{zhou2024r3dad} & ECCV 2024 & Patch displacement (Patch-Gen) & 0.734 & 0.592 & 0.749 & -- \\
PO3AD \citep{ye2025po3ad} & CVPR 2025 & Normal-guided offsets (Norm-AS) & 0.765 & 0.650 & 0.839 & 0.898 \\
DUS-Net \citep{liang2025dusnet} & ACM MM 2025 & Center/patch Gaussian noise & 0.795 & 0.847 & 0.797 & 0.712 \\
CASL \citep{zha2026casl} & AAAI 2026 & Normal-guided offsets (PO3AD) & 0.823 & 0.882 & 0.887 & 0.899 \\
AARD \citep{wu2026aard} & CVPR 2026 & Directional deformation (DA-Gen) & 0.820 & 0.860 & 0.931 & 0.936 \\
HPPF \citep{kang2026hppf} & CVPR 2026 & Kernel/sine offsets; region removal & 0.842 & 0.874 & 0.876 & 0.912 \\
PA3AD \citep{ning2026pa3ad} & PR 2026 & Physics-inspired deformation functions & 0.789 & 0.839 & 0.933 & 0.931 \\
PO3AD+AF3AD \citep{balapour2026af3ad} & ECCV 2026 & Parametric deformation families & 0.852 & 0.861 & 0.915 & 0.925 \\
MAD-3D \citep{lv2026mad3d} & IVC 2026 & Local transformations + noise queries & 0.773 & 0.836 & 0.903 & 0.950 \\
\midrule
\rowcolor{MethodRow}
\multicolumn{7}{l}{\textit{Normal-data-driven synthesis}} \\
\rowcolor{MethodRow}
\method & -- & Aligned normal-surface differences & \textbf{0.913} & \textbf{0.960} & \textbf{0.964} & \textbf{0.972} \\
\bottomrule
\end{tabularx}
\end{table*}

\begin{figure}[!b]
  \centering
  \setlength{\abovecaptionskip}{5pt}
    \includegraphics[width=\linewidth]{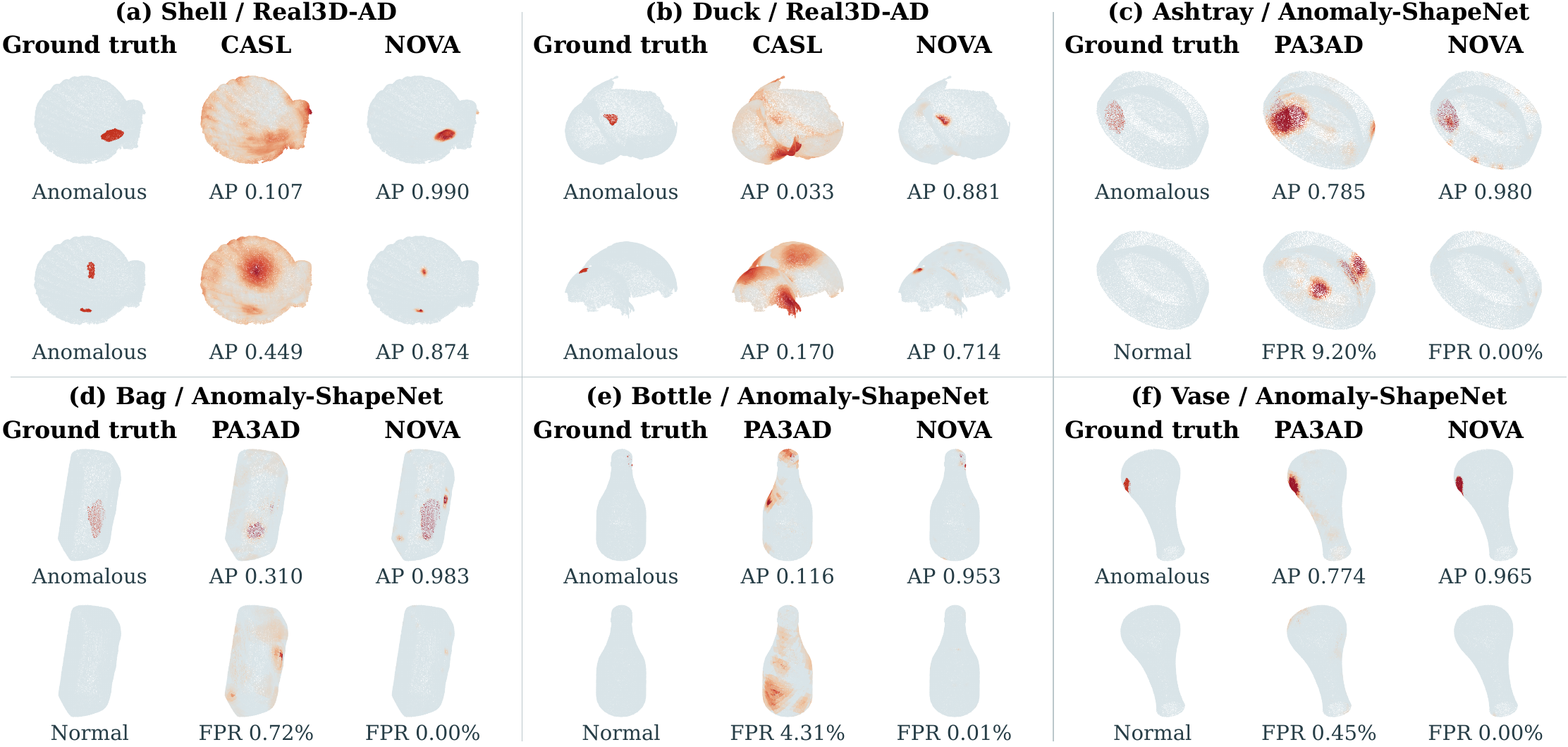}
    \caption{\textbf{Selected detection comparisons with CASL (a,b) and PA3AD (c--f).} NOVA improves point AP on anomalous objects and reduces point FPR on normal objects. Red denotes annotated anomalies.}
    \label{fig:detection_maps}
\end{figure}
\begin{samepage}
\paragraph{Qualitative comparison.}
Figure~\ref{fig:detection_maps} compares 12 selected objects with CASL \citep{zha2026casl} and PA3AD \citep{ning2026pa3ad}. NOVA has higher point AP on the eight anomalous objects and lower point FPR on the four normal objects shown with PA3AD. The CASL panels compare anomaly localization using relative score maps; the PA3AD panels also assess false positives with thresholds estimated from training-normal samples. Appendix~\ref{app:casl_qualitative} gives the display and selection protocol.\par
\end{samepage}

\subsection{Effectiveness of Anomaly Synthesis}
\label{sec:synthesis_evaluation}

Adding the anomaly-scoring branch trained on synthetic pairs improves all four metrics over normal-only detection on both datasets (Table~\ref{tab:ablations}; Section~\ref{sec:detector_evaluation}). We examine how synthesis source and quantity affect detection, and how the generated shapes vary with strength and location.

\input{sections/05_native_sources}

\paragraph{Diversity of synthesized shapes.}
Figure~\ref{fig:contribution} shows local anomalies that vary in location and shape on the same chair, without a separately designed operator for each shape; Appendix~\ref{app:synthesis_gallery} gives examples on other objects. To quantify shape variation, we compare 16 matched pairs of NOVA and Gaussian deformations on the same chair. After removing mean displacement and overall amplitude, spatial-frequency distributions describe their broad and fine-scale changes. Under this measure, the mean pairwise difference among NOVA deformations is 15.6 times that of the Gaussian control, indicating greater shape variation after controlling for amplitude.

\begin{figure}[t]
  \centering
  \setlength{\abovecaptionskip}{5pt}
  \begin{minipage}[t]{0.48\textwidth}
  \vspace{0pt}\centering
  \parbox[c][145pt][c]{\linewidth}{\centering\includegraphics[width=\linewidth,height=145pt,keepaspectratio]{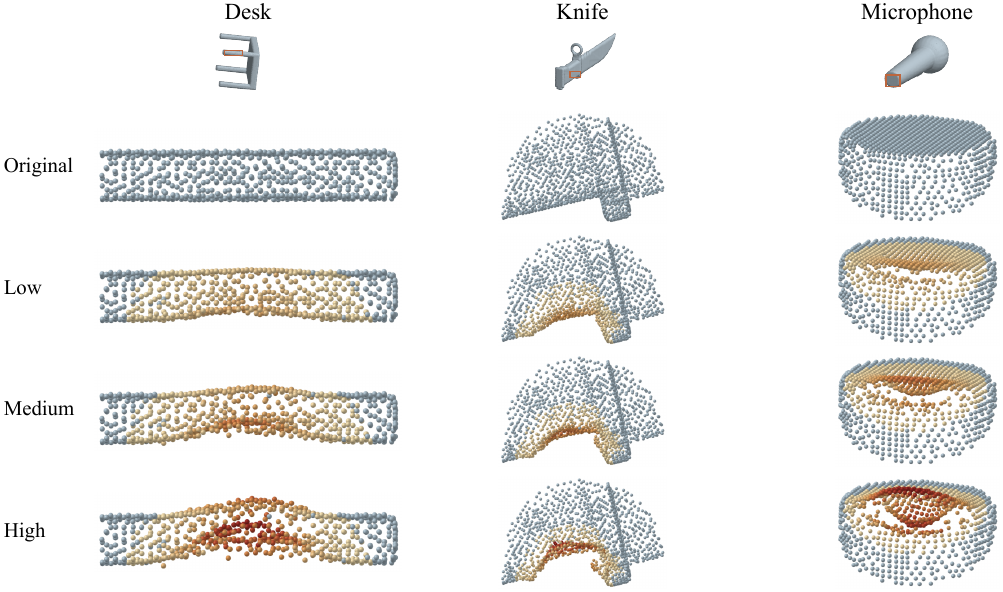}}
  \caption{\raggedright\textbf{Controllable anomaly strength.} Three objects are shown before deformation and at low, medium, and high strengths, with each region and deformation pattern fixed.}
  \label{fig:severity}
  \end{minipage}\hfill
  \begin{minipage}[t]{0.48\textwidth}
    \vspace{0pt}\centering
    \parbox[c][145pt][c]{\linewidth}{\centering\includegraphics[width=\linewidth,height=145pt,keepaspectratio]{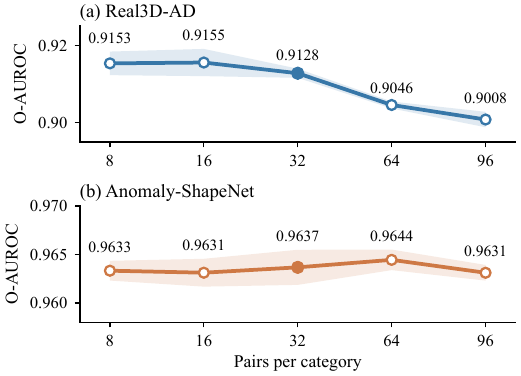}}
    \caption{\raggedright\textbf{Effect of synthesis quantity.} Different synthesis quantities are compared under the same detector settings. More anomalies do not consistently improve detection.}
    \label{fig:count}
  \end{minipage}
\end{figure}
\paragraph{Controllable deformation strength.}
Figure~\ref{fig:severity} shows local deformations of a desk, a knife, and a microphone at increasing strengths. Within each example, the object, region, and deformation pattern remain fixed; increasing only the added amplitude makes the local shape change more pronounced. This illustrates how NOVA controls deformation strength independently of the spatial pattern extracted from normal surfaces.

\paragraph{Number of synthetic training pairs.}
We examine 8, 16, 32, 64, and 96 pseudo-anomalies per category over three head-training seeds (Figure~\ref{fig:count}). Mean O-AUROC peaks at 16 pairs on Real3D-AD and 64 on Anomaly-ShapeNet; the highest point-level metrics occur at these counts as well. Increasing from 64 to 96 lowers mean O-AUROC from 90.46\% to 90.08\% and from 96.44\% to 96.31\%, respectively. All heads train from scratch for eight epochs, so larger pools entail more updates (full metrics in Appendix~\ref{app:seed_counts}). Additional controls show that the effect of synthesis quantity depends on the training budget, while longer training and a wider scoring head provide no consistent improvement across metrics and datasets (Appendix~\ref{app:quantity_controls}).

\subsection{Effectiveness of Paired Anomaly Detection}
\label{sec:detector_evaluation}

\paragraph{Comparison with normal-only detection.}
The normal-geometry branch alone already reaches O-/P-AUROC of 88.54\%/92.68\% on Real3D-AD and 96.12\%/96.94\% on Anomaly-ShapeNet, surpassing the best previously published O-/P-AUROC results in Table~\ref{tab:sota}. Normal-only uses the calibrated geometric response of the frozen normal-geometry model (Appendix~\ref{app:score_aggregation}). Table~\ref{tab:ablations} compares Normal-only with NOVA while keeping that model fixed. NOVA uses the frozen geometric features to learn anomaly scores from 32 synthetic pairs per category. P-AUROC/P-AP rises from 92.68\%/42.58\% to 95.99\%/52.18\% on Real3D-AD and from 96.94\%/73.73\% to 97.16\%/76.82\% on Anomaly-ShapeNet. These results indicate that the synthesized anomalies provide useful supervision for learning anomaly scores from normal geometric features.

\begin{table*}[!htbp]
\caption{\textbf{Detection with and without synthetic supervision.} With the normal model fixed, NOVA learns point scores from 32 pseudo-anomalies per category. It improves all four metrics over Normal-only on both datasets.}
\label{tab:ablations}
\centering
\footnotesize
\setlength{\tabcolsep}{3.5pt}
\newcommand{\branchstat}[2]{\begin{tabular}[t]{@{}c@{}}$\mathbf{#1}$\\[-2pt]{\scriptsize$\pm#2$}\end{tabular}}
\begin{tabular}{lrrrrrrrr}
\toprule
Output & \multicolumn{4}{c}{Real3D-AD} & \multicolumn{4}{c}{Anomaly-ShapeNet} \\
\cmidrule(lr){2-5}\cmidrule(lr){6-9}
 & O-AUROC & O-AP & P-AUROC & P-AP & O-AUROC & O-AP & P-AUROC & P-AP \\
\midrule
Normal-only & 0.8854 & 0.8704 & 0.9268 & 0.4258 & 0.9612 & 0.9795 & 0.9694 & 0.7373 \\
\rowcolor{MethodRow}
\method & \branchstat{0.9128}{0.0012} & \branchstat{0.8959}{0.0005} & \branchstat{0.9599}{0.0006} & \branchstat{0.5218}{0.0074} & \branchstat{0.9637}{0.0018} & \branchstat{0.9800}{0.0009} & \branchstat{0.9716}{0.0012} & \branchstat{0.7682}{0.0017} \\
\bottomrule
\end{tabular}
\end{table*}

\input{sections/05_detector_comparison}

%% file: sections/05_native_sources.tex
\paragraph{Comparison of synthesis methods.}
Table~\ref{tab:synthesis_source} compares anisotropic Gaussian deformation, strategies adapted from PO3AD, CASL, AF3AD, and PA3AD, and NOVA. Each supplies 16/32 pseudo-anomalies per Real3D-AD/Anomaly-ShapeNet category, with the normal model, head architecture, training budget, and scorer fixed. The Gaussian control forms a smooth protrusion or indentation on the same normal objects and regions, using NOVA's strength schedule to compare predefined shapes with normal-surface-derived shapes. Published methods retain their own region and deformation rules (Appendix~\ref{app:native_sources}).

On Real3D-AD, NOVA leads O-AUROC, P-AUROC, and P-AP, while AF3AD leads O-AP. NOVA achieves P-AUROC/P-AP of 96.16\%/52.49\%, compared with 94.59\%/45.91\% for Gaussian deformation. On Anomaly-ShapeNet, CASL leads O-AUROC (96.76\%) and P-AP (78.12\%), compared with NOVA's 96.37\% and 76.82\%; Gaussian deformation leads P-AUROC. No tested strategy is best across both datasets. {\color{black}These methods differ in both deformation pattern and strength. To separate the two, Table~\ref{tab:discussionR1} in Appendix~\ref{app:discussion} crosses two pattern sources (NOVA and Gaussian) with three strength rules, using 32 pairs per category. On Real3D-AD, NOVA patterns raise P-AP by 4.5--7.4 points over Gaussian patterns under every strength rule, and adding the reference $b_{\mathcal C}$ to the fixed increments raises it by a further 1.3 points. On Anomaly-ShapeNet, where normal shapes vary less, the six settings lie within about 0.6 points of each other.}

{\color{black}\paragraph{Comparison with Perlin noise.}
The lower block of Table~\ref{tab:synthesis_source} adds two Perlin-based generators with 32 pairs per category on both datasets. Perlin Raise \citep{li2026ndp} lifts small connected regions with Perlin noise; we use its published settings and express its lengths in local point spacings. The Perlin pattern places Perlin noise in NOVA regions with NOVA's boundary taper and strength. With regions and strength fixed, the NOVA pattern exceeds the Perlin pattern on Real3D-AD by 1.27 P-AP points with the default 512-point regions, and by 0.99 and 0.44 points with regions of 256 and 128 points (Table~\ref{tab:discussionK}). With its own regions and amplitude, Perlin Raise transfers well to object surfaces, and its P-AP is 2.12 and 0.54 points higher than NOVA on Real3D-AD and Anomaly-ShapeNet. Its deformations are much smaller: on Real3D-AD it displaces a median of 33 points per sample, compared with 272 for NOVA, with a similar peak displacement. Deformation size is therefore a design factor alongside the pattern source. Reducing NOVA regions to 128--256 points raises its Real3D-AD P-AP to 53.5--53.6 (Table~\ref{tab:discussionK}), recovering about two thirds of the gap to Perlin Raise. Training on NOVA and Perlin Raise samples together gives our detector's highest Real3D-AD O-AUROC, 92.60\% with 54.34\% P-AP (Table~\ref{tab:discussionC}), so the two generators combine well. On Anomaly-ShapeNet, where normal shapes vary less, the three generators lie within 1.04 P-AP points of each other, and most of the differences come from three categories (Figure~F7).}

\begin{table}[t]
\caption{\textbf{Comparison of anomaly synthesis methods with a fixed NOVA detector and equal sample counts.} No method achieves the best performance across both datasets. {\color{black}The upper block uses 16/32 pairs per Real3D-AD/Anomaly-ShapeNet category, and bold and underline mark the best two within it. The lower block uses 32 pairs per category on both datasets; the Perlin pattern uses NOVA regions and strength.}}
\label{tab:synthesis_source}
\label{tab:native_sources}
\centering
\fontsize{7.3}{8.8}\selectfont
\setlength{\tabcolsep}{1.6pt}
\renewcommand{\arraystretch}{1.05}
\newcommand{\synthstat}[2]{\begin{tabular}[t]{@{}c@{}}$#1$\\[-2.5pt]{\tiny$\pm#2$}\end{tabular}}
\begin{tabularx}{\linewidth}{@{}>{\raggedright\arraybackslash}Xl*{4}{c}@{\hspace{5pt}}*{4}{c}@{}}
\toprule
Synthesis & Venue & \multicolumn{4}{c}{Real3D-AD} & \multicolumn{4}{c}{Anomaly-ShapeNet} \\
\cmidrule(lr){3-6}\cmidrule(l){7-10}
& & O-AUROC & O-AP & P-AUROC & P-AP & O-AUROC & O-AP & P-AUROC & P-AP \\
\midrule
Gaussian deformation  &  -- & \synthstat{0.9015}{0.0008} & \synthstat{0.8883}{0.0018} & \synthstat{0.9459}{0.0011} & \synthstat{0.4591}{0.0060} & \synthstat{\underline{0.9660}}{0.0007} & \synthstat{\underline{0.9805}}{0.0002} & \synthstat{\mathbf{0.9759}}{0.0003} & \synthstat{0.7742}{0.0016} \\
PO3AD \citep{ye2025po3ad}  &  CVPR 2025 & \synthstat{0.9042}{0.0011} & \synthstat{0.8869}{0.0019} & \synthstat{0.9542}{0.0008} & \synthstat{0.4928}{0.0012} & \synthstat{0.9645}{0.0013} & \synthstat{0.9802}{0.0009} & \synthstat{0.9753}{0.0004} & \synthstat{\underline{0.7799}}{0.0024} \\
CASL \citep{zha2026casl}  &  AAAI 2026 & \synthstat{0.8970}{0.0025} & \synthstat{0.8825}{0.0011} & \synthstat{0.9487}{0.0021} & \synthstat{0.4678}{0.0107} & \synthstat{\mathbf{0.9676}}{0.0007} & \synthstat{\mathbf{0.9817}}{0.0003} & \synthstat{0.9752}{0.0005} & \synthstat{\mathbf{0.7812}}{0.0043} \\
AF3AD \citep{balapour2026af3ad}  &  ECCV 2026 & \synthstat{\underline{0.9131}}{0.0020} & \synthstat{\mathbf{0.9002}}{0.0013} & \synthstat{0.9538}{0.0023} & \synthstat{0.4970}{0.0116} & \synthstat{0.9626}{0.0014} & \synthstat{0.9795}{0.0007} & \synthstat{\underline{0.9755}}{0.0001} & \synthstat{0.7749}{0.0033} \\
PA3AD \citep{ning2026pa3ad}  &  PR 2026 & \synthstat{0.8954}{0.0080} & \synthstat{0.8786}{0.0038} & \synthstat{\underline{0.9577}}{0.0032} & \synthstat{\underline{0.5026}}{0.0157} & \synthstat{0.9648}{0.0019} & \synthstat{0.9804}{0.0009} & \synthstat{0.9732}{0.0013} & \synthstat{0.7737}{0.0024} \\
\rowcolor{MethodRow}
Ours  &  -- & \synthstat{\mathbf{0.9155}}{0.0035} & \synthstat{\underline{0.8957}}{0.0023} & \synthstat{\mathbf{0.9616}}{0.0007} & \synthstat{\mathbf{0.5249}}{0.0055} & \synthstat{0.9637}{0.0018} & \synthstat{0.9800}{0.0009} & \synthstat{0.9716}{0.0012} & \synthstat{0.7682}{0.0017} \\
\midrule
\multicolumn{10}{@{}l}{\color{black}\textit{Perlin-based synthesis, 32 pairs per category on both datasets}} \\
\textcolor{black}{Perlin pattern} & {\color{black}--} & \color{black}\synthstat{0.9127}{0.0015} & \color{black}\synthstat{0.8988}{0.0011} & \color{black}\synthstat{0.9567}{0.0010} & \color{black}\synthstat{0.5091}{0.0044} & \color{black}\synthstat{0.9661}{0.0008} & \color{black}\synthstat{0.9809}{0.0004} & \color{black}\synthstat{0.9761}{0.0000} & \color{black}\synthstat{0.7786}{0.0018} \\
\textcolor{black}{Perlin Raise \citep{li2026ndp}} & {\color{black}CVPR 2026} & \color{black}\synthstat{0.9234}{0.0018} & \color{black}\synthstat{0.9007}{0.0012} & \color{black}\synthstat{0.9660}{0.0013} & \color{black}\synthstat{0.5430}{0.0034} & \color{black}\synthstat{0.9620}{0.0006} & \color{black}\synthstat{0.9794}{0.0002} & \color{black}\synthstat{0.9740}{0.0002} & \color{black}\synthstat{0.7736}{0.0010} \\
\rowcolor{MethodRow}
\textcolor{black}{Ours} & {\color{black}--} & \color{black}\synthstat{0.9128}{0.0012} & \color{black}\synthstat{0.8959}{0.0005} & \color{black}\synthstat{0.9599}{0.0006} & \color{black}\synthstat{0.5218}{0.0074} & \color{black}\synthstat{0.9637}{0.0018} & \color{black}\synthstat{0.9800}{0.0009} & \color{black}\synthstat{0.9716}{0.0012} & \color{black}\synthstat{0.7682}{0.0017} \\
\bottomrule
\end{tabularx}
\end{table}

%% file: sections/05_detector_comparison.tex
\paragraph{Comparison with other detectors.}
Table~\ref{tab:supervised_comparison} compares detectors trained on the same NOVA pseudo-anomalies, with 16 pairs per Real3D-AD category and 32 per Anomaly-ShapeNet category. NOVA achieves higher object- and point-level metrics than the evaluated baselines in this fixed-data setting. This comparison highlights the importance of how a detector uses synthetic supervision, beyond the availability of synthetic anomalies alone. By retaining a normal-geometry reference and learning from paired synthetic anomalies, NOVA captures both what normal geometry looks like and which local changes indicate anomalies.

\begin{table}[!ht]
\caption{\textbf{Comparison of detectors trained on the same synthetic data.} Each detector retains its own training and scoring procedures. NOVA achieves the highest metrics among the reported runs.}
\label{tab:supervised_comparison}
\centering
\footnotesize
\setlength{\tabcolsep}{1.5pt}
\begin{tabular}{lrrrrrrrr}
\toprule
Detector & \multicolumn{4}{c}{Real3D-AD} & \multicolumn{4}{c}{Anomaly-ShapeNet} \\
\cmidrule(lr){2-5}\cmidrule(lr){6-9}
 & O-AUROC & O-AP & P-AUROC & P-AP & O-AUROC & O-AP & P-AUROC & P-AP \\
\midrule
PointNet++ & 0.5101 & 0.5464 & 0.5061 & 0.0147 & 0.5378 & 0.6121 & 0.5389 & 0.0299 \\
PO3AD \citep{ye2025po3ad} & \underline{0.5226} & \underline{0.5519} & \underline{0.5700} & \underline{0.0233} & \underline{0.6637} & \underline{0.7370} & \underline{0.6814} & \underline{0.1300} \\
R3D-AD \citep{zhou2024r3dad}$\dagger$ & 0.5165 & 0.5404 & 0.4852 & 0.0127 & 0.5053 & 0.6009 & 0.5051 & 0.0154 \\
\rowcolor{MethodRow}
\method & \textbf{0.9127} & \textbf{0.8933} & \textbf{0.9617} & \textbf{0.5213} & \textbf{0.9656} & \textbf{0.9810} & \textbf{0.9729} & \textbf{0.7701} \\
\bottomrule
\end{tabular}
\par\smallskip
\begin{minipage}{0.98\textwidth}\footnotesize
$\dagger$R3D-AD evaluates 4,096/2,048-point subsets on Real3D-AD/Anomaly-ShapeNet; the other detectors use 16,384 points. Training and sampling details are given in Appendix~\ref{app:supervised_comparison}.
\end{minipage}
\end{table}

%% file: sections/07_conclusion.tex
\section{Conclusion}

We presented NOVA, a variation-driven framework for 3D anomaly synthesis and detection. NOVA derives local deformation patterns from differences among aligned normal surfaces and controls their strength relative to observed normal variation, avoiding predefined anomaly shapes while producing diverse pseudo-anomalies. For detection, NOVA uses geometric features learned from normal samples to score local anomalies. Keeping the normal-geometry model fixed, it trains the anomaly-scoring branch through pointwise comparisons before and after synthetic deformation. Notably, the normal-geometry branch alone already surpasses the best published object- and point-level AUROC results on both benchmarks. With 32 pseudo-anomalies per category, P-AUROC rises from 92.68\% to 95.99\% on Real3D-AD and from 96.94\% to 97.16\% on Anomaly-ShapeNet, with O-AUROC reaching 91.28\% and 96.37\%, respectively. Increasing the synthesis quantity does not consistently yield further gains. {\color{black}Because NOVA draws its patterns from differences between normal instances, its benefit depends on how much normal samples vary: it is clear on the scanned objects of Real3D-AD and smaller on Anomaly-ShapeNet. When normal samples are nearly identical, as can occur in manufacturing, the same pipeline accepts a procedural pattern in place of the difference field (Appendix~\ref{app:limitations}).}

%% file: sections/08_statements.tex
\clearpage
\section*{Reproducibility Statement}
Section~\ref{sec:method} describes anomaly synthesis and detection, and Section~\ref{sec:experimental_setup} specifies the datasets and evaluation metrics. Appendices~\ref{app:implementation} and~\ref{app:detector_details} provide synthesis parameters, network architectures, training objectives, calibration, and training settings. Appendix~\ref{app:baselines} documents baseline and comparison protocols, and Appendix~\ref{app:detector_analysis} reports additional experiments, including multi-seed and per-category results. Code and workflow documentation are provided at \url{https://github.com/keepkeen/NOVA}.

\section*{AI Use Statement}
We used generative AI tools to assist with grammar checking, language polishing, and the organization  of parts of the code. All AI-assisted text, code, technical claims, and numerical results were reviewed and verified by the authors. The authors take full responsibility for the final content of the paper.

\section*{Acknowledgments}
This work is supported by the National Natural Science Foundation of China under Grant 62472079.

%% file: sections/appendix.tex
\renewcommand{\topfraction}{0.9}
\renewcommand{\bottomfraction}{0.8}
\renewcommand{\textfraction}{0.08}
\renewcommand{\floatpagefraction}{0.8}
\input{sections/appendix_synthesis}
\input{sections/appendix_detector}
\FloatBarrier
\input{sections/appendix_baselines}

\FloatBarrier
\input{sections/appendix_detector_analysis}

\FloatBarrier
\input{sections/appendix_limitations}

%% file: sections/appendix_synthesis.tex
\section{Synthesis Details}
\label{app:implementation}

\subsection{Computing Surface Differences}
\label{app:canonical_preprocessing}

\paragraph{Alignment and normalization.}
Normal training objects define each category's reference pose and normalization. Objects are centered individually and rigidly aligned using FPFH matching, TEASER++, and ICP refinement with multiple initializations. The training reference minimizes mean pairwise registration error. Real3D-AD uses bounding-box midpoints for instance centering; Anomaly-ShapeNet uses the midpoint of the coordinate-wise 0.5th and 99.5th percentiles. After alignment, the category center is the midpoint of pooled training bounds, and the scale is half their largest axis span with padding. The bounds use quantiles 0.005/0.995 with 5\% padding on Real3D-AD and 0.001/0.999 with 8\% padding on Anomaly-ShapeNet. Test objects are registered to the training references and use the same saved category normalization. Real3D-AD coordinates are clipped to $[-1+10^{-6},1-10^{-6}]$; Anomaly-ShapeNet coordinates remain unclipped. Transform records preserve point-label correspondence. Deterministic farthest-point sampling (FPS) then selects 16,384 points, with the same saved indices used throughout evaluation.

\paragraph{Normals and local differences.}
Normals are the smallest-eigenvalue directions of the second-moment matrices formed by 24 non-center neighbors relative to each query point. Their signs are propagated over the neighbor graph, aligned across objects to the first normal reference, and corrected by a radial check for an entirely inward orientation. Local spacing $\ell_i$ is the median distance to these 24 neighbors.

A point in the normal object $X^s$ is matched to its nearest point $j_t(i)$ in target $X^t$. A match is valid only if it is mutual and the oriented normal dot product is at least 0.5; let $\gamma_i^{s\rightarrow t}$ indicate validity. The signed offset along the source normal to the target tangent plane, in local-spacing units, is
\begin{equation}
r_i^{s\rightarrow t}=
\begin{cases}
\dfrac{(x_{j_t(i)}^t-x_i^s)^\top n_{j_t(i)}^t}
{\max(\ell_i^s,10^{-6})\,(n_i^s)^\top n_{j_t(i)}^t},
&\gamma_i^{s\rightarrow t}=1,\\
0,&\text{otherwise}.
\end{cases}
\label{eq:normal_residual}
\end{equation}

The local region $\Omega_c$ contains the 512 closest reachable points to center $c$ on a symmetrized 16-neighbor graph with Euclidean edge lengths; smaller connected components are rejected. With graph distance $d_i$ and $R_c=\max(\max_{i\in\Omega_c}d_i,10^{-12})$, the boundary weight is $w_i=[1-(d_i/R_c)^2]_+^2$, where $[\cdot]_+$ is the positive part. To separate broad surface offsets from local variation, we fit a weighted ridge trend with coefficients $\theta\in\mathbb R^4$ in tangent-plane coordinates $(\xi_i,\eta_i)$:
\begin{equation}
\theta^{s\rightarrow t}
=\arg\min_{\theta}
\sum_{i\in\Omega_c}\gamma_i^{s\rightarrow t}w_i
\bigl(r_i^{s\rightarrow t}-\psi_i^\top\theta\bigr)^2
+\lambda\|\theta\|_2^2,
\quad
\psi_i=[1,\xi_i,\eta_i,\xi_i^2+\eta_i^2]^\top.
\label{eq:trend_fit}
\end{equation}
The residual used for shape extraction is $h_i^{s\rightarrow t}=\gamma_i^{s\rightarrow t}(r_i^{s\rightarrow t}-\psi_i^\top\theta^{s\rightarrow t})$.

\subsection{Deformation Construction and Parameters}
\label{app:synthesis_details}

For each of the $T$ aligned normal targets, residual normalization is
\begin{equation}
\bar h_i^{(t)}
=\frac{h_i^{s\rightarrow t}}
{\max\!\left(Q_{0.95}(\{|h_i^{s\rightarrow t}|\};\{\gamma_i^{s\rightarrow t}w_i\}),\varepsilon\right)}.
\label{eq:target_profile_normalization}
\end{equation}
Here $Q_\tau(\{z_i\};\{\omega_i\})$ is the weighted empirical quantile: the first sorted value whose cumulative weight reaches $\tau$ times the total weight (the total is floored at $\varepsilon$); omitted weights are equal.

The combined pattern $p_i$ is given by Equation~\ref{eq:consensus_profile}. Percentile ranks $\rho_i^{(t)}$ assign average ranks to ties and are rescaled to $[0,1]$. Let $v_i$ denote the numerator of Equation~\ref{eq:consensus_profile}, set to zero at points without common valid matches or positive weight. The normalizer is $Z=\max(Q_{0.95}(\{|v_i|\};\{w_i\}),\varepsilon)$.

The normal amplitude reference is computed from surface offsets before trend removal:
\begin{equation}
b_{\mathcal C}=Q_{0.99}\!\left(
\left\{Q_{0.95}(\{|r_i^{s\rightarrow t}|\};
\{\gamma_i^{s\rightarrow t}w_i\})\right\}_{c,s,t}\right).
\label{eq:normal_boundary}
\end{equation}
The inner quantile is over neighborhood points; the outer quantile covers source--target--center combinations. Table~\ref{tab:synthesis_settings} lists the settings.

\begin{table}[!ht]
\caption{\textbf{Anomaly synthesis settings.} Both datasets share the construction settings and use 32 training pairs per category in the main experiment.}
\label{tab:synthesis_settings}
\centering\small
\begin{tabularx}{\linewidth}{@{}l>{\raggedright\arraybackslash}X@{}}
\toprule
Setting & Value\\
\midrule
Sampled points; normal/spacing neighbors & 16,384; 24 (excluding center)\\
Surface-graph neighbors; region size & 16; 512 points\\
Normal matching; valid support weight & Normal dot product $\geq0.5$; $\geq20\%$ per target\\
Trend regularization; numerical floor & $\lambda=10^{-3}$; $\varepsilon=10^{-8}$\\
Residual-amplitude and normal-reference quantiles & Weighted 95th percentile; event-wise 99th percentile\\
Added amplitudes $\Delta_e$ & $0.5,\ 1.0,\ 1.5$ (subtle, medium, strong)\\
Normal objects; targets per source & 4; the other 3 normal objects\\
Main training pairs (Real3D-AD / Anomaly-ShapeNet) & 32 / 32\\
Matched-control training pairs & 16 / 32\\
\bottomrule
\end{tabularx}
\end{table}

Each training pair contains one normal object and its deformed counterpart at a sampled center and strength. Centers are considered in fixed-seed random order and require at least 20\% valid support weight per target.

\subsection{Synthesis Examples Across Categories}
\label{app:synthesis_gallery}

\begin{figure*}[!ht]
  \centering
  \includegraphics[width=0.90\textwidth]{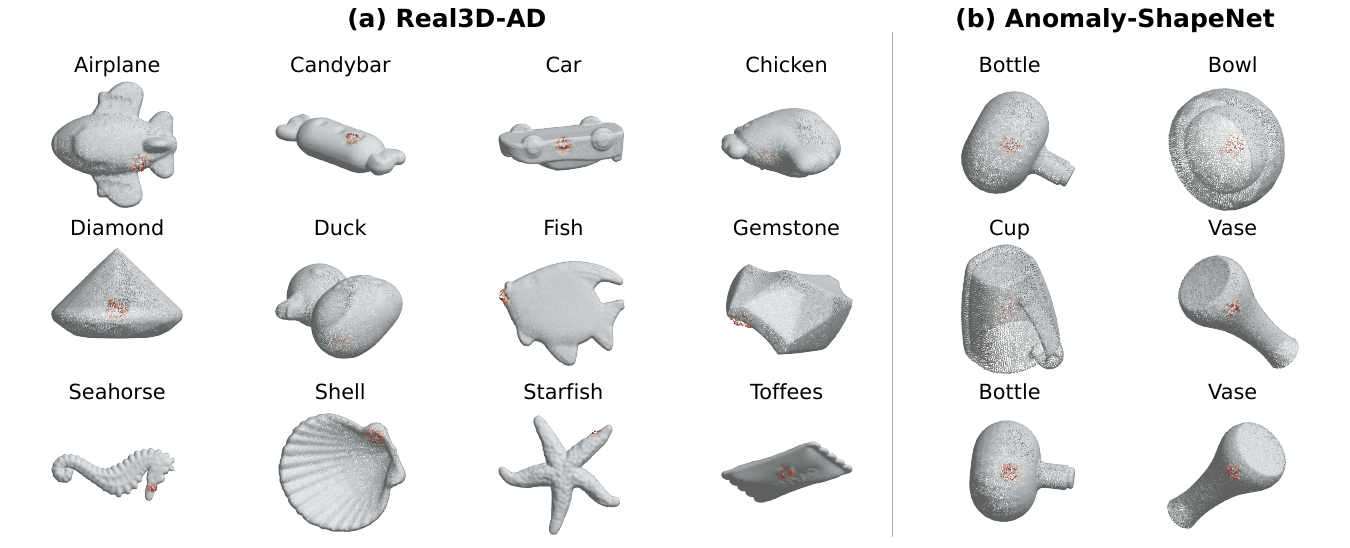}
  \caption{\textbf{Anomaly synthesis across object categories.} The same procedure generates local anomalies on (a) Real3D-AD and (b) Anomaly-ShapeNet. Warmer colors indicate larger point displacement.}
  \label{fig:gallery_a}
\end{figure*}

Figure~\ref{fig:gallery_a} applies the same synthesis procedure to additional objects from Real3D-AD and Anomaly-ShapeNet.

%% file: sections/appendix_detector.tex
\section{Detector Details}
\label{app:detector_details}

The encoder and covariance predictor learn from normal data; synthetic pairs update only the anomaly-scoring head.

\subsection{Local Encoding and Covariance Prediction}
\label{app:network_architectures}

\paragraph{Neighborhood representation.}
The encoder uses 15 neighbors excluding the center point. Let $\mu_i$ and $M_i$ be their centroid and centered second-moment matrix, and define $S_i^{\mathrm{loc}}=M_i/\max(\operatorname{tr}M_i,\varepsilon)$. A shared radial MLP embeds $\log(1+\|x_j-\mu_i\|_2^2)$ for each neighbor. Mean, standard-deviation, and maximum pooling give 48 channels; adding $\log(1+\operatorname{tr}M_i)$ and $\|S_i^{\mathrm{loc}}\|_F$ forms the 50-dimensional input to the 32-dimensional descriptor encoder. Table~\ref{tab:network_shapes} gives the layer dimensions.

\paragraph{Conditional covariance network.}
The query and matched-reference descriptors contribute 64 input channels. Eight scalars summarize the two log-traces and shape Frobenius norms, the query--reference shape inner product, the log-squared centroid gap, and the two shape inner products with the centroid-gap matrix. In Equation~\ref{eq:covariance_main}, $S_i^q$ and $S_{ir}^r$ are the corresponding trace-normalized matrices $S^{\mathrm{loc}}$. With centroid difference $g_{ir}=\mu_i^q-\mu_{ir}^r$, the remaining matrix is $S_{ir}^g=g_{ir}g_{ir}^{\top}/(\|g_{ir}\|_2^2+\varepsilon)$. The resulting 72-dimensional input is mapped to a 64-dimensional matching feature and then four outputs $(\beta_0,\beta_q,\beta_r,\beta_g)$. The covariance is
\begin{equation}
\Sigma_{ir}=\lambda_{\mathrm{iso}}I+
\lambda_q S_i^q+\lambda_r S_{ir}^r+\lambda_g S_{ir}^g,
\label{eq:covariance_main}
\end{equation}
where $I$ is the identity matrix and the weights are positive. The shape matrices describe the directional spread of the two neighborhoods and their centroid difference; their weights are parameterized as
\begin{equation}
\begin{aligned}
\lambda_{\mathrm{iso}}
&=\sigma_0^2\exp(2\log 4\,\tanh \beta_0),\\
\lambda_a
&=8\sigma_0^2\operatorname{sigmoid}(\beta_a),
\qquad a\in\{q,r,g\}.
\end{aligned}
\label{eq:conditional_covariance}
\end{equation}
We use $\varepsilon=10^{-8}$ and a fixed scale $\sigma_0=0.0062600793$ in normalized-coordinate units. This scale is estimated from the minimum nearest-neighbor distance to the four normal references for every sixteenth point of the Real3D-AD clean and scan-perturbed training samples. Distances are pooled across categories, and their 75th percentile is taken with a floor of $10^{-4}$. Anomaly-ShapeNet uses the same scale with independently initialized learnable weights. The positive isotropic term and positive-semidefinite shape terms keep the covariance positive definite.

\paragraph{Normal fitting.}
Let $j_r(i)$ select the nearest reference point, $d_{ir}=x_{j_r(i)}^r-x_i$, and $\mathcal R_i$ contain the valid references. The Gaussian energy and mixture negative log likelihood are
\begin{equation}
\begin{aligned}
e_{ir}&=\tfrac12(d_{ir}^{\top}\Sigma_{ir}^{-1}d_{ir}
+\log|\Sigma_{ir}|+3\log(2\pi)),\\
\mathcal L_{\mathrm{NG}}&=-\frac1N\sum_i\log\left[
\frac1{M_{\mathcal C}}\sum_{r\in\mathcal R_i}\exp(-e_{ir})\right].
\end{aligned}
\label{eq:normal_branch_loss}
\end{equation}
Here $N$ is the query point count and $M_{\mathcal C}=4$ the reference count. The mixture weight remains $1/M_{\mathcal C}$ when invalid references are masked. All four references are used, except that Anomaly-ShapeNet excludes a clean query's own reference during normal fitting and calibration.

\begin{table}[!ht]
\caption{\textbf{Network architecture and parameter counts.} The architecture differs only in the scoring-head input width. Paired values denote Real3D-AD/Anomaly-ShapeNet; counts include biases and normalization parameters.}
\label{tab:network_shapes}
\centering\small
\begin{tabularx}{\linewidth}{@{}lXr@{}}
\toprule
Component & Mapping & Parameters\\
\midrule
Local encoder & Radial $1\to16\to16$; pooled $50\to64\to32$, final LayerNorm & 5,712\\
Matching features & $72\to64\to64$ & 8,832\\
Covariance gates & $64\to4$ & 260\\
Anomaly-scoring head & $D\to64\to64\to1$; $D=233/236$ & 19,201 / 19,393\\
\bottomrule
\end{tabularx}
\end{table}
Arrows denote affine layers, with SiLU after hidden layers except where LayerNorm is specified. The normal-geometry branch has 14,804 trainable parameters; the fixed $\sigma_0$ buffer is excluded.

\subsection{Anomaly-Scoring Head Inputs}
\label{app:evidence_architecture}

Table~\ref{tab:evidence_features} lists the head's inputs from the frozen normal-geometry branch, including local descriptors and reference-wise summaries.

\begin{table}[H]
\caption{\textbf{Inputs to the anomaly-scoring head.} Features come from the frozen normal-geometry branch; datasets differ in the displacement channels. Mean/max/std summarize references, and zero marks an omitted group.}
\label{tab:evidence_features}
\centering\small
\begin{tabular}{l rr}
\toprule
Feature group & Real3D-AD & Anomaly-ShapeNet \\
\midrule
Query local geometry descriptor & 32 & 32 \\
Mean/max/std of 64-D matching features & 192 & 192 \\
Mean/max/std of Mahalanobis statistics & 3 & 3 \\
Mean/max/std of covariance log-determinants & 3 & 3 \\
Mean/max/std of displacement magnitudes & 0 & 3 \\
Reference-agreement statistics & 3 & 3 \\
\midrule
Total & 233 & 236 \\
\bottomrule
\end{tabular}
\end{table}

Reference agreement is measured from the Gaussian-mixture posterior over references. On Real3D-AD, we omit one reference at a time and summarize the posterior entropy by its mean, maximum, and population standard deviation. The geometry, Mahalanobis, and log-determinant summaries are computed within each three-reference subset and averaged across the four subsets; direct displacement magnitudes are excluded. Anomaly-ShapeNet uses the full valid bank, with normalized posterior entropy, maximum posterior probability, and posterior population standard deviation as its three agreement channels, plus three summaries of $\|d_{ir}\|_2$.

Inputs are standardized using clean and scan-perturbed normal samples. The MLP has a zero-initialized output layer, no dropout, and no additional normalization; it is trained with Equation~\ref{eq:evidence_loss}.

\subsection{Score Calibration and Spatial Aggregation}
\label{app:score_aggregation}

In Equation~\ref{eq:evidence_calibration}, raw-score quantiles are estimated per category from clean and scan-perturbed normal samples after head training. These fixed quantiles calibrate all test objects of that category.

The spatial operator $\mathcal A$ in Equation~\ref{eq:point_object_scoring} uses two rounds of neighbor averaging:
\begin{equation}
 \mathcal{G}_{16}(v)_i
 =
 \operatorname{Mean}_{j\in\mathcal{N}_{16}(i)}
 \operatorname{Mean}_{k\in\mathcal{N}_{16}(j)}v_k.
\label{eq:graph_propagation}
\end{equation}
$\mathcal N_{16}(i)$ includes the query point, and $\mathcal A(v)_i=\operatorname{softplus}(\mathcal G_{16}(v)_i)$. NOVA uses $\mathcal A(E)$ for point localization and its maximum for object scoring.

\paragraph{Normal-only comparison.}
The Normal-only output uses the same frozen normal-geometry model without the anomaly-scoring head. For valid references $\mathcal R_i$, it takes the minimum standardized geometric deviation,
\begin{equation}
D_i^M=\min_{r\in\mathcal R_i}d_{ir}^{\top}\Sigma_{ir}^{-1}d_{ir},
\label{eq:normal_departure_main}
\end{equation}
and transforms it to $T_i^N=-\log\overline F_{\chi_3^2}(D_i^M)$, where $\overline F_{\chi_3^2}$ is the chi-square survival function with three degrees of freedom. Let $q_p^N$ be the $p$th percentile of $T^N$ on normal calibration data. The calibrated geometric response is
\begin{equation}
z_i^N=\frac{T_i^N-q_{99}^N}{\max(q_{99}^N-q_{90}^N,10^{-6})}.
\label{eq:normal_tail_calibration}
\end{equation}
Geometric quantiles are pooled across training categories and fixed before head training. Real3D-AD uses held-out normal variants after initial likelihood fitting; Anomaly-ShapeNet uses clean and scan-perturbed normal samples after normal fitting. The chi-square transform places geometric deviations on a common reference scale. Normal-only uses $\mathcal A(z^N)$ for localization and its maximum for object scoring.

\subsection{Training Settings}
\label{app:training_settings}

The head is trained for eight epochs with the normal-geometry branch frozen. Both stages use AdamW \citep{loshchilov2019adamw} with initial learning rate $3\!\times\!10^{-4}$. Within each dataset, the normal-geometry model and scoring head each share parameters across categories. Synthesis strengths are listed in Table~\ref{tab:synthesis_settings}; seed variability is reported in Appendix~\ref{app:seed_counts}.

Real3D-AD uses 768 likelihood-fitting updates followed by the normal-only refinement below; Anomaly-ShapeNet uses likelihood fitting alone for eight epochs of 192 updates. Head-training seeds vary the head initialization and sample order, with the normal-geometry model and synthesis pool fixed. For NOVA, shaded bands and $\pm$ values indicate sample standard deviations across head-training seeds.

\subsection{Real3D-AD Normal-Only Refinement}
\label{app:normal_continuation}

Before freezing the Real3D-AD normal-geometry branch, we refine it to suppress high responses on normal surfaces while retaining their likelihood. This stage uses only clean and scan-perturbed normal samples, with all four references. Training mixes groups of two clean queries and one scan-perturbed query with scan-only groups. Each group contributes equally, and gradients from eight groups are accumulated per optimizer update.

Let $g_i$ denote the learned Gaussian-mixture log likelihood minus that of the same reference mixture with fixed isotropic covariance $\sigma_0^2I$. Let $\hat z_i$ be the calibrated geometric response in Equation~\ref{eq:normal_tail_calibration}, computed with the current normal model and quantiles fixed after the initial likelihood-fitting stage. For a normal query $X$, let $\hat o(X)$ be the mean of its largest 1\% of point responses $\operatorname{softplus}(\hat z_i)$, before neighborhood aggregation. With $h(v)=0.1\operatorname{softplus}(v/0.1)$, we minimize
\begin{equation}
\mathcal L_{\mathrm{refine}}
=\operatorname{Mean}_i[0.05-g_i]_+
+0.25\operatorname{Mean}_i h(\hat z_i)
+\operatorname{Mean}_{X}h(\hat o(X)-1).
\label{eq:normal_continuation}
\end{equation}
Here $[v]_+=\max(v,0)$. The pointwise means include all points of the normal queries in each group, and the last mean is over those queries. The first term preserves likelihood gain; the remaining terms penalize high point responses and their upper tail within each object.

Refinement updates both the local encoder and covariance predictor for 1,536 steps (eight epochs of 192 updates), using a fresh AdamW optimizer with learning rate $3\!\times\!10^{-4}$, weight decay $10^{-4}$, cosine learning-rate decay, and gradient clipping at 1. The normal-model seed is fixed at 20260812. The calibration quantiles remain fixed throughout refinement and subsequent head training. At 16,384 points, the top-1\% training statistic averages 164 responses. At inference, the object score is the maximum of the spatially aggregated point map (Appendix~\ref{app:score_aggregation}).

%% file: sections/appendix_baselines.tex
\section{Baseline and Comparison Protocols}
\label{app:baselines}

\subsection{Published Results in Table~\ref{tab:sota}}
\label{app:published_results}

Table~\ref{tab:sota} reproduces baseline results reported in the cited papers, their supplementary materials, and published benchmark comparisons \citep{liu2023real3dad,li2024anomalyshapenet,kim2026sedir}. A dash indicates that the selected source provides no result for the category set evaluated here. CPMF's Real3D-AD results follow its published journal version. DUS-Net uses the main results, which differ from its abstract. AARD's Anomaly-ShapeNet O-AUROC is retained as reported, although its correspondence to the standard 40-category average is unspecified.

Over three seeds, PO3AD with AF3AD synthesis reports standard deviations of 0.012, 0.019, 0.021, and 0.016 for the four columns of Table~\ref{tab:sota}. NOVA's corresponding values are given in Table~\ref{tab:seed_count} at 32 pairs.

\input{sections/appendix_synthesis_analysis}
\input{sections/appendix_casl_qualitative}

%% file: sections/appendix_synthesis_analysis.tex
\subsection{Implementation of Comparison Synthesis Methods}
\label{app:native_sources}

Table~\ref{tab:native_sources} uses four synthesis strategies adapted to the same aligned 16,384-point normal objects. Normals are estimated from 24 neighbors. Each generator operates in its native centered, rotated, and normalized coordinates; its displacement is then mapped back to the original coordinates, preserving point indices and leaving unselected points unchanged. Each source provides 16/32 pseudo-anomalies per Real3D-AD/Anomaly-ShapeNet category, with the NOVA detector and head-training settings fixed.

On Anomaly-ShapeNet, normal-model fitting, head training, and calibration use the same 40 categories as evaluation. All sources share the frozen normal-geometry model, 1,312 test objects, point sampling, labels, and three head-training seeds. Metrics are macro-averaged over categories within each seed.

\paragraph{PO3AD.}
Following the normal-guided displacement formulation of \citet{ye2025po3ad}, we partition the object into 64 patches and select one from the first half of the patch list, as in the released sampler. Points in that patch move along their normals or the opposite direction, with a common random sign. Displacement decreases linearly with distance from the patch center and is rescaled to $[0,1]$ before multiplication by a magnitude sampled uniformly from $[0.06,0.12]$. Our implementation of the published equations uses signed normals in place of the coordinatewise absolute normals used by the released implementation.

\paragraph{CASL.}
CASL adopts the same normal-guided local displacement strategy \citep{zha2026casl}, with magnitude sampled uniformly from $[0.06,0.12]$ and signed normals in our implementation of the published equations. The main difference is region selection. On Real3D-AD, the released sampler first selects one side of a random plane and draws a patch count $J\in\{10,\ldots,100\}$ with probability proportional to $\exp[-(1/J-0.05)^2/(2\cdot0.015^2)]$. On Anomaly-ShapeNet it uses 100 patches. One patch is selected from the full patch list; its displacement is restored to the original complete point cloud.

\paragraph{AF3AD.}
We use the released modular synthesizer of \citet{balapour2026af3ad} with the PO3AD integration's 64-patch partition. A patch is selected from the full list, and one of 11 deformation presets is sampled uniformly. These include bulges, dents, ridges, trenches, shear, ripples, and directional stretching. Radius and magnitude use uniform ranges $[0.03,0.25]$ and $[0.06,0.12]$, respectively; the micro-dimple preset applies five successive local deformations. Outputs whose final coordinates are exactly unchanged are redrawn, so this comparison samples AF3AD conditional on nonzero deformation. The retained pools contain 192 accepted samples from 213 attempts on Real3D-AD and 1,280 from 1,358 attempts on the original 40 Anomaly-ShapeNet categories.

\paragraph{PA3AD.}
We independently implement the paper equations of \citet{ning2026pa3ad}: normal-directed Gaussian bulges and concavities, signed displacements along the leading local principal axis for cracks, and weighted bending displacements around an axis. Hole generation is excluded to preserve point correspondence. The four retained types have probabilities $7/18$, $7/18$, $1/9$, and $1/9$. Magnitude is uniform on $[0.08,0.24]$. We also sample Gaussian width independently from this interval, since its distribution is unspecified. The released region selector uses size 0.05. Bending follows the leading local principal axis with the released radial window, constant inside radius $r$ and quadratically tapered to zero at $1.5r$; its denominator uses a $10^{-8}$ stabilizer.

%% file: sections/appendix_casl_qualitative.tex
\subsection{Qualitative Comparison Protocol}
\label{app:casl_qualitative}

\paragraph{Samples and correspondence.}
Released CASL/PA3AD checkpoints retain their native preprocessing and scorers. NOVA uses 32 pairs per category and the first head-training seed, with 40 Anomaly-ShapeNet categories for training and evaluation. Scores are mapped to the same 16,384 points for metric computation and rendering, using identical views and depth ordering. The 12 selected examples comprise two anomalies each from Shell and Duck for CASL and one anomalous/normal pair each from Ashtray, Bag, Bottle, and Vase for PA3AD. They illustrate localization improvements and, for PA3AD, reduced false positives. Category-average performance is reported separately; all evaluated candidates are retained in the experiment records.

\paragraph{Display and calibration.}
CASL colors show within-object relative intensity, using linear min--max scaling for each method; point AP uses raw scores. PA3AD panels use fixed category-wise scales: four training-normal objects determine each method's median $q_{50}$ and 99th percentile $q_{99}$. NOVA excludes a calibration query from its own reference bank and uses all references for test objects. Quantiles use the higher order statistic. Colors show $\operatorname{clip}((s-q_{50})/\max(q_{99}-q_{50},10^{-8}),0,3)$ for point score $s$, and point FPR is the fraction of ground-truth normal points with $s>q_{99}$. All panels display every point.

%% file: sections/appendix_detector_analysis.tex
\section{Additional Results}
\label{app:detector_analysis}

\subsection{Complete Results of the Synthesis Quantity Study}
\label{app:seed_counts}
\input{sections/appendix_seed_counts}

\input{sections/appendix_quantity_controls}

\input{sections/appendix_alignment}

\input{sections/appendix_supervised_comparison}
\input{sections/appendix_percategory}

%% file: sections/appendix_seed_counts.tex
Table~\ref{tab:seed_count} gives the complete metrics for Figure~\ref{fig:count}, using nested pools of 8, 16, 32, 64, and 96 pseudo-anomalies per category and the same 40 Anomaly-ShapeNet categories for normal-geometry training and evaluation.

\begin{table}[H]
\caption{\textbf{Effect of synthesis quantity on detection.} Under eight-epoch head training, 96 pairs yield lower mean O-AUROC than 64 on both datasets. Shading marks the 32-pair main setting on both datasets. The best and second-best means are shown in bold and underlined, respectively.}
\label{tab:seed_count}
\centering
\footnotesize
\setlength{\tabcolsep}{3pt}
\begin{tabular}{lrcccc}
\toprule
Dataset & Count & O-AUROC & O-AP & P-AUROC & P-AP \\
\midrule
Real3D-AD & 8 & $\underline{0.9153}\pm0.0030$ & $0.8937\pm0.0024$ & $\underline{0.9599}\pm0.0009$ & $0.5181\pm0.0020$ \\
 & 16 & $\mathbf{0.9155}\pm0.0035$ & $\underline{0.8957}\pm0.0023$ & $\mathbf{0.9616}\pm0.0007$ & $\mathbf{0.5249}\pm0.0055$ \\
\rowcolor{MethodRow}
 & 32 & $0.9128\pm0.0012$ & $\mathbf{0.8959}\pm0.0005$ & $\underline{0.9599}\pm0.0006$ & $\underline{0.5218}\pm0.0074$ \\
 & 64 & $0.9046\pm0.0009$ & $0.8907\pm0.0015$ & $0.9547\pm0.0013$ & $0.4916\pm0.0048$ \\
 & 96 & $0.9008\pm0.0020$ & $0.8862\pm0.0013$ & $0.9537\pm0.0017$ & $0.4889\pm0.0093$ \\
\midrule
Anomaly-ShapeNet & 8 & $0.9633\pm0.0010$ & $0.9798\pm0.0006$ & $0.9724\pm0.0002$ & $\underline{0.7689}\pm0.0019$ \\
 & 16 & $0.9631\pm0.0014$ & $0.9797\pm0.0007$ & $0.9723\pm0.0009$ & $0.7684\pm0.0008$ \\
\rowcolor{MethodRow}
 & 32 & $\underline{0.9637}\pm0.0018$ & $0.9800\pm0.0009$ & $0.9716\pm0.0012$ & $0.7682\pm0.0017$ \\
 & 64 & $\mathbf{0.9644}\pm0.0011$ & $\mathbf{0.9806}\pm0.0004$ & $\mathbf{0.9733}\pm0.0003$ & $\mathbf{0.7704}\pm0.0007$ \\
 & 96 & $0.9631\pm0.0008$ & $\underline{0.9801}\pm0.0005$ & $\underline{0.9730}\pm0.0010$ & $0.7676\pm0.0028$ \\
\bottomrule
\end{tabular}
\end{table}

%% file: sections/appendix_quantity_controls.tex
\subsubsection{Training Budget and Scoring-Head Width}
\label{app:quantity_controls}

The eight-epoch quantity study changes both the synthesis pool size and the number of optimizer updates. We examine these effects using 32, 64, and 96 pairs per category, two scoring-head widths, and training durations up to 32 epochs. Tables~\ref{tab:quantity_controls_real3d} and~\ref{tab:quantity_controls_asn} report all evaluated configurations on Real3D-AD and Anomaly-ShapeNet.

\paragraph{Controlled settings.}
The normal-geometry model, nested synthesis pools, features, loss, optimizer, and calibration remain fixed. We compare two-hidden-layer MLPs of width 64 and 128. Each configuration is trained from scratch for 32 epochs with three head-training seeds and evaluated at epochs 8, 16, and 32. Additional checkpoints at epoch 24 for 32 pairs and epoch 12 for 64 pairs give equal-update comparisons: $32\times24=64\times12=96\times8=768$ updates per category. Each update processes one normal/anomaly/scan-perturbed group. The tables include all 132 evaluations from 36 training runs, using Equation~\ref{eq:point_object_scoring} and the main dataset splits. Metrics are averaged over categories within each seed, then over the three head-training seeds.

\paragraph{Equal-update comparison.}
With width 64 and matched updates, Real3D-AD O-AUROC is 0.8993, 0.8997, and 0.9008 for 32, 64, and 96 pairs, compared with 0.9128, 0.9046, and 0.9008 after eight epochs. Width 128 gives similarly close equal-update values of 0.8997, 0.8993, and 0.8994. Anomaly-ShapeNet shows metric-dependent differences at equal updates. Thus, the quantity trend depends on the training budget.

\paragraph{Longer training and a wider head.}
Longer training and a wider head give mixed results across metrics and datasets. For 32 pairs and width 64, extending training from eight to 32 epochs lowers Real3D-AD O-AUROC from 0.9128 to 0.8978. The same change raises Anomaly-ShapeNet P-AUROC from 0.9716 to 0.9732 while lowering O-AUROC from 0.9637 to 0.9624. Width 128 also provides no consistent improvement. The main comparisons retain 32 pairs, width 64, and eight epochs.

\input{sections/appendix_quantity_controls_tables}

%% file: sections/appendix_quantity_controls_tables.tex
\begin{table}[H]
\caption{\textbf{Synthesis quantity, training duration, and scoring-head width on Real3D-AD.} Shading marks the main setting; $\dagger$ marks equal-update configurations (768 updates per category). Matching updates reduces O-AUROC differences across sample counts; longer training and wider heads provide no consistent improvement.}
\label{tab:quantity_controls_real3d}
\centering\footnotesize
\setlength{\tabcolsep}{3pt}
\begin{tabular}{rrrcccc}
\toprule
Pairs & Width & Epochs & O-AUROC & O-AP & P-AUROC & P-AP \\
\midrule
\rowcolor{MethodRow}
32 & 64 & 8 & $0.9128\pm0.0012$ & $0.8959\pm0.0005$ & $0.9599\pm0.0006$ & $0.5218\pm0.0074$ \\
32 & 64 & 16 & $0.9037\pm0.0005$ & $0.8891\pm0.0005$ & $0.9565\pm0.0016$ & $0.4996\pm0.0092$ \\
32$\dagger$ & 64 & 24 & $0.8993\pm0.0017$ & $0.8842\pm0.0008$ & $0.9485\pm0.0053$ & $0.4867\pm0.0060$ \\
32 & 64 & 32 & $0.8978\pm0.0006$ & $0.8836\pm0.0004$ & $0.9509\pm0.0006$ & $0.4802\pm0.0015$ \\
64 & 64 & 8 & $0.9046\pm0.0009$ & $0.8907\pm0.0015$ & $0.9547\pm0.0013$ & $0.4916\pm0.0048$ \\
64$\dagger$ & 64 & 12 & $0.8997\pm0.0037$ & $0.8852\pm0.0003$ & $0.9495\pm0.0034$ & $0.4850\pm0.0137$ \\
64 & 64 & 16 & $0.8976\pm0.0014$ & $0.8836\pm0.0021$ & $0.9497\pm0.0055$ & $0.4777\pm0.0059$ \\
64 & 64 & 32 & $0.8974\pm0.0026$ & $0.8810\pm0.0028$ & $0.9498\pm0.0036$ & $0.4808\pm0.0016$ \\
96$\dagger$ & 64 & 8 & $0.9008\pm0.0020$ & $0.8862\pm0.0013$ & $0.9537\pm0.0017$ & $0.4889\pm0.0093$ \\
96 & 64 & 16 & $0.8961\pm0.0029$ & $0.8803\pm0.0033$ & $0.9490\pm0.0048$ & $0.4746\pm0.0162$ \\
96 & 64 & 32 & $0.8983\pm0.0039$ & $0.8801\pm0.0026$ & $0.9544\pm0.0029$ & $0.4907\pm0.0160$ \\
\midrule
32 & 128 & 8 & $0.9088\pm0.0019$ & $0.8933\pm0.0017$ & $0.9583\pm0.0012$ & $0.5124\pm0.0046$ \\
32 & 128 & 16 & $0.9038\pm0.0016$ & $0.8893\pm0.0018$ & $0.9560\pm0.0018$ & $0.5004\pm0.0073$ \\
32$\dagger$ & 128 & 24 & $0.8997\pm0.0036$ & $0.8832\pm0.0013$ & $0.9491\pm0.0052$ & $0.4937\pm0.0036$ \\
32 & 128 & 32 & $0.8999\pm0.0022$ & $0.8853\pm0.0020$ & $0.9506\pm0.0022$ & $0.4881\pm0.0065$ \\
64 & 128 & 8 & $0.9030\pm0.0015$ & $0.8890\pm0.0007$ & $0.9534\pm0.0029$ & $0.4849\pm0.0085$ \\
64$\dagger$ & 128 & 12 & $0.8993\pm0.0056$ & $0.8835\pm0.0026$ & $0.9469\pm0.0054$ & $0.4834\pm0.0166$ \\
64 & 128 & 16 & $0.8985\pm0.0013$ & $0.8825\pm0.0011$ & $0.9515\pm0.0065$ & $0.4835\pm0.0064$ \\
64 & 128 & 32 & $0.8992\pm0.0039$ & $0.8811\pm0.0048$ & $0.9522\pm0.0052$ & $0.4949\pm0.0009$ \\
96$\dagger$ & 128 & 8 & $0.8994\pm0.0025$ & $0.8850\pm0.0021$ & $0.9537\pm0.0021$ & $0.4845\pm0.0141$ \\
96 & 128 & 16 & $0.8970\pm0.0018$ & $0.8799\pm0.0013$ & $0.9502\pm0.0028$ & $0.4782\pm0.0108$ \\
96 & 128 & 32 & $0.8958\pm0.0025$ & $0.8786\pm0.0014$ & $0.9546\pm0.0017$ & $0.4919\pm0.0073$ \\
\bottomrule
\end{tabular}
\end{table}

\begin{table}[H]
\caption{\textbf{Synthesis quantity, training duration, and scoring-head width on Anomaly-ShapeNet.} Shading marks the main setting; $\dagger$ marks equal-update configurations (768 updates per category). Longer training can improve point AUROC while reducing object AUROC; a wider head gives mixed results.}
\label{tab:quantity_controls_asn}
\centering\footnotesize
\setlength{\tabcolsep}{3pt}
\begin{tabular}{rrrcccc}
\toprule
Pairs & Width & Epochs & O-AUROC & O-AP & P-AUROC & P-AP \\
\midrule
\rowcolor{MethodRow}
32 & 64 & 8 & $0.9637\pm0.0018$ & $0.9800\pm0.0009$ & $0.9716\pm0.0012$ & $0.7682\pm0.0017$ \\
32 & 64 & 16 & $0.9632\pm0.0011$ & $0.9800\pm0.0006$ & $0.9727\pm0.0001$ & $0.7726\pm0.0022$ \\
32$\dagger$ & 64 & 24 & $0.9619\pm0.0012$ & $0.9795\pm0.0007$ & $0.9728\pm0.0008$ & $0.7678\pm0.0030$ \\
32 & 64 & 32 & $0.9624\pm0.0015$ & $0.9796\pm0.0007$ & $0.9732\pm0.0005$ & $0.7705\pm0.0045$ \\
64 & 64 & 8 & $0.9644\pm0.0011$ & $0.9806\pm0.0004$ & $0.9733\pm0.0003$ & $0.7704\pm0.0007$ \\
64$\dagger$ & 64 & 12 & $0.9625\pm0.0009$ & $0.9797\pm0.0005$ & $0.9727\pm0.0008$ & $0.7702\pm0.0016$ \\
64 & 64 & 16 & $0.9637\pm0.0010$ & $0.9803\pm0.0003$ & $0.9737\pm0.0005$ & $0.7697\pm0.0048$ \\
64 & 64 & 32 & $0.9629\pm0.0012$ & $0.9800\pm0.0004$ & $0.9733\pm0.0005$ & $0.7683\pm0.0055$ \\
96$\dagger$ & 64 & 8 & $0.9631\pm0.0008$ & $0.9801\pm0.0005$ & $0.9730\pm0.0010$ & $0.7676\pm0.0028$ \\
96 & 64 & 16 & $0.9627\pm0.0012$ & $0.9796\pm0.0008$ & $0.9730\pm0.0008$ & $0.7657\pm0.0081$ \\
96 & 64 & 32 & $0.9593\pm0.0025$ & $0.9783\pm0.0013$ & $0.9731\pm0.0007$ & $0.7638\pm0.0020$ \\
\midrule
32 & 128 & 8 & $0.9635\pm0.0026$ & $0.9801\pm0.0013$ & $0.9719\pm0.0013$ & $0.7695\pm0.0018$ \\
32 & 128 & 16 & $0.9616\pm0.0025$ & $0.9792\pm0.0008$ & $0.9726\pm0.0003$ & $0.7670\pm0.0105$ \\
32$\dagger$ & 128 & 24 & $0.9622\pm0.0017$ & $0.9797\pm0.0012$ & $0.9730\pm0.0005$ & $0.7674\pm0.0039$ \\
32 & 128 & 32 & $0.9626\pm0.0025$ & $0.9799\pm0.0009$ & $0.9733\pm0.0002$ & $0.7699\pm0.0024$ \\
64 & 128 & 8 & $0.9638\pm0.0016$ & $0.9803\pm0.0008$ & $0.9732\pm0.0006$ & $0.7662\pm0.0043$ \\
64$\dagger$ & 128 & 12 & $0.9619\pm0.0003$ & $0.9795\pm0.0002$ & $0.9723\pm0.0010$ & $0.7608\pm0.0041$ \\
64 & 128 & 16 & $0.9633\pm0.0014$ & $0.9803\pm0.0007$ & $0.9735\pm0.0001$ & $0.7605\pm0.0083$ \\
64 & 128 & 32 & $0.9620\pm0.0013$ & $0.9797\pm0.0005$ & $0.9736\pm0.0005$ & $0.7678\pm0.0031$ \\
96$\dagger$ & 128 & 8 & $0.9625\pm0.0002$ & $0.9800\pm0.0003$ & $0.9730\pm0.0010$ & $0.7659\pm0.0024$ \\
96 & 128 & 16 & $0.9609\pm0.0009$ & $0.9791\pm0.0006$ & $0.9730\pm0.0007$ & $0.7604\pm0.0064$ \\
96 & 128 & 32 & $0.9572\pm0.0013$ & $0.9773\pm0.0006$ & $0.9732\pm0.0008$ & $0.7655\pm0.0084$ \\
\bottomrule
\end{tabular}
\end{table}

%% file: sections/appendix_alignment.tex
\subsection{Test-Time Sensitivity to Alignment Errors}
\label{app:alignment}

NOVA compares each query with aligned normal references, so registration errors can change its responses. We estimate residual transforms on normal training data using the registration core with FPFH features \citep{rusu2009fpfh}, TEASER++ global registration \citep{yang2021teaser}, fallback initializations, and ICP refinement \citep{besl1992icp}. We replay these transforms on all 1,206 Real3D-AD and 1,312 Anomaly-ShapeNet test objects, covering all 12 and the original 40 categories, respectively. We use the main models trained with 32 synthetic pairs per category and three head-training seeds on both datasets; the Anomaly-ShapeNet model is trained only on those 40 categories. Scoring follows Equation~\ref{eq:point_object_scoring}: the anomaly map is $\mathcal A(E)$ and the object score is its maximum.

\paragraph{Residual estimation.} For each category, three normal training objects are moved by a fixed random rigid transform (a 15$^\circ$ rotation and a translation of 2\% of the bounding-box diagonal) and registered again. Three types of residual are measured for each object:
\emph{self}, registering the transformed object back to its own scan;
\emph{cross-instance}, registering the untransformed object to a different normal object; and
\emph{repeatability}, the difference between the cross-instance registrations with and without the initial transform.
Each residual is applied to every test object of the category, with point sampling, labels, normal references, calibration, and scoring unchanged. All residuals are retained, including poor fits. We average over categories and the three residual replicates within each head-training seed, then summarize across seeds.

\paragraph{Results.} Table~\ref{tab:alignment} reports class-macro changes. Median rotation/RMS displacement for self, cross-instance, and repeatability are respectively 0.027$^\circ$/0.014\%, 0.044$^\circ$/0.027\%, and 0.054$^\circ$/0.035\% on Real3D-AD; on Anomaly-ShapeNet they are 3.85$^\circ$/1.51\%, 0.097$^\circ$/0.058\%, and 1.96$^\circ$/0.76\%. RMS is normalized by the object bounding-box diagonal. Small medians do not exclude poor fits: some residual rotations approach 180$^\circ$.

The largest setting-averaged decreases occur in P-AP, from 0.5218 to 0.5148 on Real3D-AD under cross-instance residuals and from 0.7682 to 0.7601 on Anomaly-ShapeNet under repeatability residuals. Individual categories are more sensitive: the largest absolute P-AP losses for a single residual and head-training seed are 0.1351 for Chicken (cross-instance) and 0.2999 for cap4 (self). Thus, the modest dataset-average changes coexist with substantial localization losses on some categories.

This experiment isolates test-time sensitivity, keeping the synthesis pool and trained models fixed. Self-recovery uses known-pose ground truth; cross-instance transforms also reflect shape differences. The replay measures responses to these specified residuals, whose distribution may differ from actual test-set registration errors. Sensitivity of synthesis to misaligned normal surfaces remains a separate question.

\begin{table}[!ht]
\caption{\textbf{Test-time alignment sensitivity of NOVA.} Fixed main models are evaluated under registration residuals estimated from normal training objects. Unperturbed rows report AUROC/AP; other rows report absolute changes. Dataset-average changes are small, with larger losses on individual categories.}
\label{tab:alignment}
\centering
\fontsize{8}{9.6}\selectfont
\setlength{\tabcolsep}{2pt}
\begin{tabular}{llrrrr}
\toprule
Dataset & Setting & O-AUROC & O-AP & P-AUROC & P-AP \\
\midrule
\multirow{4}{*}{Real3D-AD} & Unperturbed & $0.9128\pm0.0012$ & $0.8959\pm0.0005$ & $0.9599\pm0.0006$ & $0.5218\pm0.0074$ \\
 & Self & $+0.0002\pm0.0002$ & $+0.0001\pm0.0002$ & $+0.0002\pm0.0001$ & $+0.0001\pm0.0000$ \\
 & Cross-instance & $-0.0034\pm0.0004$ & $-0.0024\pm0.0002$ & $-0.0031\pm0.0003$ & $-0.0070\pm0.0002$ \\
 & Repeatability & $-0.0007\pm0.0005$ & $-0.0004\pm0.0003$ & $0.0000\pm0.0000$ & $+0.0005\pm0.0002$ \\
\midrule
\multirow{4}{*}{Anomaly-ShapeNet} & Unperturbed & $0.9637\pm0.0018$ & $0.9800\pm0.0009$ & $0.9716\pm0.0012$ & $0.7682\pm0.0017$ \\
 & Self & $-0.0041\pm0.0009$ & $-0.0022\pm0.0004$ & $+0.0006\pm0.0002$ & $-0.0053\pm0.0004$ \\
 & Cross-instance & $-0.0001\pm0.0003$ & $0.0000\pm0.0002$ & $+0.0004\pm0.0002$ & $-0.0010\pm0.0001$ \\
 & Repeatability & $-0.0024\pm0.0010$ & $-0.0013\pm0.0004$ & $-0.0003\pm0.0001$ & $-0.0081\pm0.0004$ \\
\bottomrule
\end{tabular}
\par\smallskip
\begin{minipage}{0.98\textwidth}\footnotesize
Each setting uses 36/120 residuals across the 12/40 Real3D-AD/Anomaly-ShapeNet categories. Values are rounded to four decimal places.
\end{minipage}
\end{table}

%% file: sections/appendix_supervised_comparison.tex
\subsection{Detector Training with Fixed Synthetic Data}
\label{app:supervised_comparison}

All detectors in Table~\ref{tab:supervised_comparison} use the same NOVA-generated anomalies: 16/32 pairs per Real3D-AD/Anomaly-ShapeNet category. This experiment compares how complete detectors use this shared synthetic data, with the training and sampling settings given below. Results use one training seed and each detector's own training and scoring procedures. PointNet++ \citep{qi2017pointnet2} is supervised by normal and anomalous point labels.

\paragraph{PO3AD and R3D-AD.}
PO3AD uses its offset-prediction objective with 1,000 training epochs (12,000 updates per category), pointwise offset $L_1$ scores, and the mean point score for object detection. Evaluation covers all 12 Real3D-AD and the original 40 Anomaly-ShapeNet categories, with 1,206 and 1,312 test objects, respectively, at 16,384 points per object. R3D-AD uses batch size 128, Adam with learning rate $10^{-3}$, and 40,000 updates, with its relative-reconstruction loss and 200-step diffusion decoder unchanged. It scores distances to reconstructed points and uses its reweighted maximum for object detection on the same test objects. R3D-AD keeps its respective 4,096- and 2,048-point resolutions: deterministic per-object subsets are drawn from the 16,384-point grids, and the corresponding labels are used for point evaluation. For both detectors, AUROC and AP are recomputed from the saved point and object scores with category-wise macro averaging.

\paragraph{PointNet++ training.}
The baseline is a category-specific PointNet++ with four set-abstraction and four feature-propagation stages, XYZ-only inputs, batch normalization, dropout 0.5, and a binary point-logit output. It is trained from random initialization with Adam \citep{kingma2015adam} (learning rate $10^{-3}$, weight decay $10^{-4}$); each batch contains four groups of anomalous, clean, and scan-perturbed normal clouds at 16,384 points. The training duration is selected on held-out queries from the highest-indexed normal object of each category, by minimizing a class-balanced validation BCE with validation every four epochs (32--200 epochs, plateau learning-rate halving, early stopping after ten unsuccessful checks). Scans are assigned to normal objects by median nearest-neighbor distance, and ambiguous scans are excluded during selection. The final model is retrained on all normal objects, scans, and pseudo-anomalies for the selected duration, which ranges from 32 to 68 epochs on Real3D-AD and 32 to 76 on Anomaly-ShapeNet.

%% file: sections/appendix_percategory.tex
\subsection{Per-Category Results}
\label{app:per_class}

Tables~\ref{tab:real_perclass_all} and~\ref{tab:asn_perclass_all_a} give per-category Normal-only and NOVA results using three head-training seeds and 32 pairs per category on both datasets. NOVA values are seed means; Normal-only uses the same fixed normal-geometry model. Anomaly-ShapeNet uses the original 40 categories only.

\begin{table}[H]
\caption{\textbf{Per-category detection results on Real3D-AD.} NOVA and Normal-only use the same normal-geometry model. Synthetic supervision improves all four category averages.}
\label{tab:real_perclass_all}
\centering
\footnotesize
\setlength{\tabcolsep}{2.8pt}
\begin{tabular}{lrrrrrrrr}
\toprule
& \multicolumn{4}{c}{Object-level} & \multicolumn{4}{c}{Point-level} \\
\cmidrule(lr){2-5}\cmidrule(lr){6-9}
& \multicolumn{2}{c}{AUROC} & \multicolumn{2}{c}{AP} & \multicolumn{2}{c}{AUROC} & \multicolumn{2}{c}{AP} \\
Category & \shortstack{Normal-\\only} & \method & \shortstack{Normal-\\only} & \method & \shortstack{Normal-\\only} & \method & \shortstack{Normal-\\only} & \method \\
\midrule
Airplane & 0.7088 & 0.8009 & 0.7334 & 0.8270 & 0.8757 & 0.9461 & 0.2282 & 0.3225 \\
Candybar & 0.9488 & 0.9700 & 0.9516 & 0.9755 & 0.9164 & 0.9620 & 0.2020 & 0.5450 \\
Car & 0.8552 & 0.8907 & 0.8670 & 0.9220 & 0.9439 & 0.9730 & 0.4370 & 0.6530 \\
Chicken & 0.8504 & 0.8420 & 0.8868 & 0.8369 & 0.8541 & 0.8993 & 0.3825 & 0.4789 \\
Diamond & 0.9832 & 0.9893 & 0.9827 & 0.9906 & 0.9285 & 0.9763 & 0.4903 & 0.7024 \\
Duck & 0.7588 & 0.8403 & 0.6695 & 0.7310 & 0.9146 & 0.9637 & 0.0602 & 0.0961 \\
Fish & 1.0000 & 1.0000 & 1.0000 & 1.0000 & 0.9780 & 0.9940 & 0.8463 & 0.9048 \\
Gemstone & 0.7260 & 0.7967 & 0.6353 & 0.6899 & 0.8693 & 0.9071 & 0.0404 & 0.0542 \\
Seahorse & 0.9976 & 0.9972 & 0.9977 & 0.9974 & 0.9657 & 0.9708 & 0.7994 & 0.8064 \\
Shell & 0.9295 & 0.9370 & 0.8317 & 0.8638 & 0.9827 & 0.9869 & 0.7313 & 0.7311 \\
Starfish & 0.9616 & 0.9689 & 0.9658 & 0.9698 & 0.9720 & 0.9780 & 0.7733 & 0.7946 \\
Toffees & 0.9044 & 0.9203 & 0.9230 & 0.9472 & 0.9209 & 0.9616 & 0.1191 & 0.1726 \\
\midrule
\rowcolor{MethodRow}
Macro & 0.8854 & 0.9128 & 0.8704 & 0.8959 & 0.9268 & 0.9599 & 0.4258 & 0.5218 \\
\bottomrule
\end{tabular}
\end{table}

\FloatBarrier
\begingroup
\footnotesize
\setlength{\tabcolsep}{2.8pt}
\setlength{\LTpre}{4pt}
\setlength{\LTpost}{6pt}
\setlength{\LTcapwidth}{\textwidth}
\begin{longtable}{@{}lrrrrrrrr@{}}
\caption{\textbf{Per-category detection results on Anomaly-ShapeNet.} NOVA and Normal-only are evaluated on the same 40 categories used for training. Synthetic supervision improves all four category averages.}
\label{tab:asn_perclass_all_a}\\
\toprule

& \multicolumn{4}{c}{Object-level} & \multicolumn{4}{c}{Point-level} \\
\cmidrule(lr){2-5}\cmidrule(lr){6-9}
& \multicolumn{2}{c}{AUROC} & \multicolumn{2}{c}{AP} & \multicolumn{2}{c}{AUROC} & \multicolumn{2}{c}{AP} \\
Category & \shortstack{Normal-\\only} & \method & \shortstack{Normal-\\only} & \method & \shortstack{Normal-\\only} & \method & \shortstack{Normal-\\only} & \method \\
\midrule
\endfirsthead
\multicolumn{9}{l}{\small Table~\thetable\ continued: Anomaly-ShapeNet category results}\\
\toprule

& \multicolumn{4}{c}{Object-level} & \multicolumn{4}{c}{Point-level} \\
\cmidrule(lr){2-5}\cmidrule(lr){6-9}
& \multicolumn{2}{c}{AUROC} & \multicolumn{2}{c}{AP} & \multicolumn{2}{c}{AUROC} & \multicolumn{2}{c}{AP} \\
Category & \shortstack{Normal-\\only} & \method & \shortstack{Normal-\\only} & \method & \shortstack{Normal-\\only} & \method & \shortstack{Normal-\\only} & \method \\
\midrule
\endhead
\midrule
\multicolumn{9}{r}{\emph{Continued on next page}}\\
\endfoot
\bottomrule
\endlastfoot
ashtray0 & 1.0000 & 1.0000 & 1.0000 & 1.0000 & 0.9777 & 0.9802 & 0.7526 & 0.7603 \\
bag0 & 0.9810 & 0.9810 & 0.9805 & 0.9805 & 0.9835 & 0.9876 & 0.6709 & 0.6903 \\
bottle0 & 1.0000 & 1.0000 & 1.0000 & 1.0000 & 0.9946 & 0.9827 & 0.9091 & 0.9264 \\
bottle1 & 1.0000 & 1.0000 & 1.0000 & 1.0000 & 0.9325 & 0.9405 & 0.5248 & 0.5361 \\
bottle3 & 1.0000 & 1.0000 & 1.0000 & 1.0000 & 0.9604 & 0.9628 & 0.5662 & 0.5726 \\
bowl0 & 1.0000 & 1.0000 & 1.0000 & 1.0000 & 0.9916 & 0.9942 & 0.9143 & 0.9342 \\
bowl1 & 0.9370 & 0.9852 & 0.9619 & 0.9890 & 0.9662 & 0.9666 & 0.7599 & 0.8476 \\
bowl2 & 1.0000 & 1.0000 & 1.0000 & 1.0000 & 0.9657 & 0.9836 & 0.7783 & 0.8596 \\
bowl3 & 1.0000 & 1.0000 & 1.0000 & 1.0000 & 0.9911 & 0.9906 & 0.8738 & 0.8684 \\
bowl4 & 0.9926 & 0.9827 & 0.9940 & 0.9871 & 0.9890 & 0.9879 & 0.8796 & 0.8934 \\
bowl5 & 1.0000 & 1.0000 & 1.0000 & 1.0000 & 0.9898 & 0.9967 & 0.8864 & 0.9273 \\
bucket0 & 0.9746 & 0.9735 & 0.9869 & 0.9865 & 0.8802 & 0.8901 & 0.2861 & 0.2744 \\
bucket1 & 0.9079 & 0.9397 & 0.9509 & 0.9649 & 0.9708 & 0.9765 & 0.7823 & 0.8345 \\
cap0 & 0.8593 & 0.8667 & 0.9218 & 0.9238 & 0.9775 & 0.9774 & 0.9171 & 0.9256 \\
cap3 & 0.9053 & 0.8982 & 0.9471 & 0.9432 & 0.9709 & 0.9761 & 0.7843 & 0.8600 \\
cap4 & 0.9228 & 0.9123 & 0.9528 & 0.9498 & 0.9819 & 0.9637 & 0.6228 & 0.7312 \\
cap5 & 0.9895 & 0.9848 & 0.9917 & 0.9885 & 0.9954 & 0.9967 & 0.6961 & 0.7576 \\
cup0 & 1.0000 & 1.0000 & 1.0000 & 1.0000 & 0.9966 & 0.9980 & 0.8670 & 0.8801 \\
cup1 & 1.0000 & 1.0000 & 1.0000 & 1.0000 & 0.9814 & 0.9868 & 0.8274 & 0.8472 \\
eraser0 & 1.0000 & 1.0000 & 1.0000 & 1.0000 & 0.9853 & 0.9831 & 0.8755 & 0.9120 \\
headset0 & 1.0000 & 1.0000 & 1.0000 & 1.0000 & 0.9693 & 0.9764 & 0.3705 & 0.4025 \\
headset1 & 1.0000 & 1.0000 & 1.0000 & 1.0000 & 0.9698 & 0.9748 & 0.5038 & 0.5146 \\
helmet0 & 0.8696 & 0.8667 & 0.9294 & 0.9358 & 0.9449 & 0.9545 & 0.7183 & 0.7639 \\
helmet1 & 1.0000 & 1.0000 & 1.0000 & 1.0000 & 0.9886 & 0.9919 & 0.8464 & 0.8585 \\
helmet2 & 0.8899 & 0.8251 & 0.9466 & 0.9169 & 0.9538 & 0.9420 & 0.7318 & 0.7674 \\
helmet3 & 0.9879 & 0.9919 & 0.9923 & 0.9945 & 0.9975 & 0.9984 & 0.9242 & 0.9331 \\
jar0 & 1.0000 & 1.0000 & 1.0000 & 1.0000 & 0.9317 & 0.9312 & 0.2828 & 0.2760 \\
microphone0 & 1.0000 & 1.0000 & 1.0000 & 1.0000 & 0.9758 & 0.9821 & 0.8456 & 0.9015 \\
shelf0 & 0.8522 & 0.8300 & 0.9278 & 0.9110 & 0.9129 & 0.8975 & 0.6695 & 0.6976 \\
tap0 & 1.0000 & 0.9525 & 1.0000 & 0.9711 & 0.9868 & 0.9861 & 0.8329 & 0.8652 \\
tap1 & 0.9852 & 0.9617 & 0.9881 & 0.9712 & 0.9912 & 0.9834 & 0.6924 & 0.6778 \\
vase0 & 1.0000 & 1.0000 & 1.0000 & 1.0000 & 0.9896 & 0.9913 & 0.8514 & 0.8777 \\
vase1 & 0.9952 & 0.9968 & 0.9952 & 0.9968 & 0.8559 & 0.8756 & 0.6409 & 0.6579 \\
vase2 & 1.0000 & 1.0000 & 1.0000 & 1.0000 & 0.9731 & 0.9795 & 0.3298 & 0.3232 \\
vase3 & 0.8606 & 0.8636 & 0.9291 & 0.9308 & 0.9723 & 0.9711 & 0.8195 & 0.8524 \\
vase4 & 0.8909 & 0.9455 & 0.9506 & 0.9721 & 0.9839 & 0.9855 & 0.8497 & 0.9170 \\
vase5 & 1.0000 & 1.0000 & 1.0000 & 1.0000 & 0.9773 & 0.9935 & 0.8670 & 0.9247 \\
vase7 & 1.0000 & 1.0000 & 1.0000 & 1.0000 & 0.9961 & 0.9985 & 0.9046 & 0.9194 \\
vase8 & 0.7909 & 0.8556 & 0.8997 & 0.9285 & 0.9668 & 0.9684 & 0.8377 & 0.8749 \\
vase9 & 0.8545 & 0.9333 & 0.9333 & 0.9589 & 0.9561 & 0.9589 & 0.7980 & 0.8826 \\
\midrule
\rowcolor{MethodRow}
Macro & 0.9612 & 0.9637 & 0.9795 & 0.9800 & 0.9694 & 0.9716 & 0.7373 & 0.7682 \\
\end{longtable}
\endgroup

%% file: sections/appendix_limitations.tex
\clearpage
\section{Limitations}
\label{app:limitations}

NOVA derives deformation patterns from aligned normal objects of the same category, so the range of synthesized shapes depends on the variation present in the normal training set; categories whose normal objects are nearly identical provide fewer distinct patterns. {\color{black}When normal samples are exactly identical, the difference field is zero and the same pipeline accepts a procedural pattern in its place; the Gaussian settings of Table~\ref{tab:discussionR1} correspond to this substitution.} The test-time registration diagnostic in Appendix~\ref{app:alignment} evaluates the main detector and shows modest dataset-average changes alongside substantial localization losses on some categories. {\color{black}Misaligned normal references during synthesis change Real3D-AD P-AP by at most 0.41 points up to a $1^\circ$ rotation and a translation of 0.5\% of the bounding-box diagonal, about ten times the measured residuals, while a $3^\circ$ rotation lowers it by about 2 points; on Anomaly-ShapeNet every tested level stays within 0.10 points (Table~\ref{tab:discussionR2}).} The evaluation covers geometric anomalies in two public point-cloud benchmarks without color or texture, and the relative effectiveness of synthesis strategies differs between them.

%% file: sections/appendix_discussion.tex
\begingroup
\color{black}
\section{Additional Analyses}
\label{app:discussion}

Unless a setting is varied explicitly, experiments cover all 12 Real3D-AD and 40 Anomaly-ShapeNet categories with 32 normal/deformed pairs per category, eight epochs, and three head-training seeds. The normal-geometry model and the synthesis pool are fixed across seeds. We report the mean and sample standard deviation of category-averaged metrics in percent.

\paragraph{Summary.}
On Real3D-AD, deformation patterns taken from normal surfaces raise P-AP by 4.5--7.4 points over a Gaussian pattern and by 0.4--1.3 points over a Perlin pattern with the same regions and strength (Tables~R1 and~K), and freezing the normal-geometry branch is worth 11.2 points over joint training (Table~D). P-AP changes by at most 0.73 points under the strength settings (Table~B) and stays within 0.41 points under reference misalignment of up to $1^\circ$ and 0.5\%D (Table~R2). Two synthetic pairs per category and an anomaly-scoring head of about 4{,}000 parameters keep the accuracy of the default model (Table~G). Trained on NOVA and Perlin Raise samples together, the detector reaches 92.60 O-AUROC and 54.34 P-AP on Real3D-AD (Table~C). On Anomaly-ShapeNet, where normal shapes differ less, procedural patterns perform on par with the normal-derived pattern or up to about one point higher (Tables~R1 and~C).

The upper block of Table~2 uses 16 pairs per category on Real3D-AD; its lower block and the controls here use 32 pairs. Sections~3.2 and~4.3 summarize the strength, pattern-source and Perlin results in the main text.

\subsection{Pattern Source and Strength Reference}
Table~\ref{tab:discussionR1} separates the pattern source from the amplitude reference; Section~4.3 summarizes it. Regions, boundary taper, increments and detector training are shared across the six settings.

\renewcommand{\thetable}{R1}
\begin{table}[!htbp]
\centering
\caption{\textcolor{black}{Pattern source and strength rule.}}\label{tab:discussionR1}
{\color{black}\renewcommand{\thetable}{R1}\fontsize{8}{9.5}\selectfont
\setlength{\tabcolsep}{3pt}
\renewcommand{\arraystretch}{1.12}
\begin{tabular}{@{}llrrrr@{}}
\toprule
Pattern & Strength reference & O-AUROC & O-AP & P-AUROC & P-AP \\
\midrule
\multicolumn{6}{@{}l}{\textit{Real3D-AD}} \\
\rowcolor{MethodRow}
Normal-surface (NOVA) & Per-category & 91.28{\scriptsize\,$\pm$\,0.12} & 89.59{\scriptsize\,$\pm$\,0.05} & 95.99{\scriptsize\,$\pm$\,0.06} & 52.18{\scriptsize\,$\pm$\,0.74} \\
 & Dataset-level & 91.33{\scriptsize\,$\pm$\,0.32} & 89.61{\scriptsize\,$\pm$\,0.20} & 96.14{\scriptsize\,$\pm$\,0.15} & 52.17{\scriptsize\,$\pm$\,0.97} \\
 & Increments only & 91.20{\scriptsize\,$\pm$\,0.40} & 89.88{\scriptsize\,$\pm$\,0.22} & 95.64{\scriptsize\,$\pm$\,0.23} & 50.88{\scriptsize\,$\pm$\,1.24} \\
Gaussian & Per-category & 90.03{\scriptsize\,$\pm$\,0.13} & 88.65{\scriptsize\,$\pm$\,0.15} & 94.66{\scriptsize\,$\pm$\,0.09} & 46.45{\scriptsize\,$\pm$\,0.58} \\
 & Dataset-level & 90.36{\scriptsize\,$\pm$\,0.18} & 88.95{\scriptsize\,$\pm$\,0.21} & 94.98{\scriptsize\,$\pm$\,0.20} & 47.67{\scriptsize\,$\pm$\,1.03} \\
 & Increments only & 89.24{\scriptsize\,$\pm$\,0.24} & 88.24{\scriptsize\,$\pm$\,0.24} & 93.72{\scriptsize\,$\pm$\,0.19} & 43.44{\scriptsize\,$\pm$\,1.01} \\
\midrule
\multicolumn{6}{@{}l}{\textit{Anomaly-ShapeNet}} \\
\rowcolor{MethodRow}
Normal-surface (NOVA) & Per-category & 96.37{\scriptsize\,$\pm$\,0.18} & 98.00{\scriptsize\,$\pm$\,0.09} & 97.16{\scriptsize\,$\pm$\,0.12} & 76.82{\scriptsize\,$\pm$\,0.17} \\
 & Dataset-level & 96.34{\scriptsize\,$\pm$\,0.22} & 98.00{\scriptsize\,$\pm$\,0.10} & 97.20{\scriptsize\,$\pm$\,0.11} & 76.89{\scriptsize\,$\pm$\,0.15} \\
 & Increments only & 96.31{\scriptsize\,$\pm$\,0.29} & 97.99{\scriptsize\,$\pm$\,0.12} & 97.19{\scriptsize\,$\pm$\,0.12} & 76.81{\scriptsize\,$\pm$\,0.19} \\
Gaussian & Per-category & 96.60{\scriptsize\,$\pm$\,0.07} & 98.05{\scriptsize\,$\pm$\,0.02} & 97.59{\scriptsize\,$\pm$\,0.03} & 77.42{\scriptsize\,$\pm$\,0.16} \\
 & Dataset-level & 96.57{\scriptsize\,$\pm$\,0.09} & 98.04{\scriptsize\,$\pm$\,0.03} & 97.59{\scriptsize\,$\pm$\,0.03} & 77.43{\scriptsize\,$\pm$\,0.22} \\
 & Increments only & 96.41{\scriptsize\,$\pm$\,0.16} & 97.99{\scriptsize\,$\pm$\,0.07} & 97.58{\scriptsize\,$\pm$\,0.01} & 77.09{\scriptsize\,$\pm$\,0.25} \\
\bottomrule
\end{tabular}
}

\par\vspace{5pt}\begin{minipage}{\linewidth}\small\color{black} Each amplitude reference is added to $\Delta\in\{0.5,1.0,1.5\}$ in local-spacing units. Increments only sets the reference to zero.\end{minipage}

\end{table}

\subsection{Misaligned References during Synthesis}
References are perturbed before correspondences, patterns and amplitude references are recomputed. We regenerate all pairs and retrain the anomaly-scoring head. The normal model and test set remain fixed. On Real3D-AD, every setting up to $1^\circ$ + 0.5\%D stays within 0.41 percentage points of the unperturbed P-AP, and all Anomaly-ShapeNet settings stay within 0.10 (Table~\ref{tab:discussionR2}).

Under the $3^\circ$ reference perturbation on Real3D-AD, the normalizer $Z$ of Sec.~3.2 became unstable in regions with very sparse common matches. We now compute $Z$ over the commonly valid support. With unperturbed references, P-AP changes from 52.18 to 52.28 on Real3D-AD and from 76.82 to 76.90 on Anomaly-ShapeNet. Table~R2 uses this version with its own unperturbed baseline; all other tables use the definition in the main text.

\renewcommand{\thetable}{R2}
\begin{table}[!htbp]
\centering
\caption{\textcolor{black}{Reference perturbations before synthesis, using the revised pattern normalizer.}}\label{tab:discussionR2}
{\color{black}\renewcommand{\thetable}{R2}\fontsize{8}{9.5}\selectfont
\setlength{\tabcolsep}{3pt}
\renewcommand{\arraystretch}{1.12}
\begin{tabular}{@{}lrrrrr@{}}
\toprule
Perturbation & Surface (\%D) & O-AUROC & O-AP & P-AUROC & P-AP \\
\midrule
\multicolumn{6}{@{}l}{\textit{Real3D-AD}} \\
\rowcolor{MethodRow}
None & 0.00 & 91.30{\scriptsize\,$\pm$\,0.21} & 89.58{\scriptsize\,$\pm$\,0.12} & 96.01{\scriptsize\,$\pm$\,0.08} & 52.28{\scriptsize\,$\pm$\,0.75} \\
Rotation 0.25$^\circ$ & 0.09 & 91.35{\scriptsize\,$\pm$\,0.17} & 89.65{\scriptsize\,$\pm$\,0.01} & 95.98{\scriptsize\,$\pm$\,0.04} & 52.43{\scriptsize\,$\pm$\,0.84} \\
Translation 0.1\%D & 0.10 & 91.24{\scriptsize\,$\pm$\,0.23} & 89.56{\scriptsize\,$\pm$\,0.08} & 95.97{\scriptsize\,$\pm$\,0.13} & 52.07{\scriptsize\,$\pm$\,1.04} \\
0.25$^\circ$ + 0.1\%D & 0.14 & 91.23{\scriptsize\,$\pm$\,0.29} & 89.51{\scriptsize\,$\pm$\,0.02} & 95.98{\scriptsize\,$\pm$\,0.12} & 52.33{\scriptsize\,$\pm$\,1.01} \\
Rotation 1$^\circ$ & 0.33 & 91.34{\scriptsize\,$\pm$\,0.10} & 89.68{\scriptsize\,$\pm$\,0.16} & 96.01{\scriptsize\,$\pm$\,0.13} & 52.15{\scriptsize\,$\pm$\,0.95} \\
Translation 0.5\%D & 0.44 & 91.51{\scriptsize\,$\pm$\,0.22} & 89.71{\scriptsize\,$\pm$\,0.05} & 96.07{\scriptsize\,$\pm$\,0.09} & 52.69{\scriptsize\,$\pm$\,0.93} \\
1$^\circ$ + 0.5\%D & 0.46 & 91.41{\scriptsize\,$\pm$\,0.04} & 89.76{\scriptsize\,$\pm$\,0.10} & 95.99{\scriptsize\,$\pm$\,0.02} & 52.35{\scriptsize\,$\pm$\,0.38} \\
Rotation 3$^\circ$ & 0.60 & 90.35{\scriptsize\,$\pm$\,0.13} & 88.96{\scriptsize\,$\pm$\,0.16} & 95.55{\scriptsize\,$\pm$\,0.08} & 50.18{\scriptsize\,$\pm$\,0.12} \\
Translation 1\%D & 0.65 & 91.51{\scriptsize\,$\pm$\,0.48} & 89.66{\scriptsize\,$\pm$\,0.11} & 95.94{\scriptsize\,$\pm$\,0.15} & 52.32{\scriptsize\,$\pm$\,1.55} \\
3$^\circ$ + 1\%D & 0.84 & 90.79{\scriptsize\,$\pm$\,0.69} & 89.09{\scriptsize\,$\pm$\,0.42} & 95.73{\scriptsize\,$\pm$\,0.29} & 50.99{\scriptsize\,$\pm$\,1.69} \\
\midrule
\multicolumn{6}{@{}l}{\textit{Anomaly-ShapeNet}} \\
\rowcolor{MethodRow}
None & 0.00 & 96.39{\scriptsize\,$\pm$\,0.16} & 98.02{\scriptsize\,$\pm$\,0.08} & 97.22{\scriptsize\,$\pm$\,0.08} & 76.90{\scriptsize\,$\pm$\,0.16} \\
Rotation 0.25$^\circ$ & 0.09 & 96.33{\scriptsize\,$\pm$\,0.18} & 97.99{\scriptsize\,$\pm$\,0.09} & 97.23{\scriptsize\,$\pm$\,0.09} & 76.96{\scriptsize\,$\pm$\,0.13} \\
Translation 0.1\%D & 0.10 & 96.34{\scriptsize\,$\pm$\,0.20} & 97.99{\scriptsize\,$\pm$\,0.09} & 97.22{\scriptsize\,$\pm$\,0.08} & 76.83{\scriptsize\,$\pm$\,0.08} \\
0.25$^\circ$ + 0.1\%D & 0.14 & 96.40{\scriptsize\,$\pm$\,0.18} & 98.03{\scriptsize\,$\pm$\,0.08} & 97.24{\scriptsize\,$\pm$\,0.08} & 76.91{\scriptsize\,$\pm$\,0.13} \\
Rotation 1$^\circ$ & 0.34 & 96.53{\scriptsize\,$\pm$\,0.22} & 98.09{\scriptsize\,$\pm$\,0.11} & 97.21{\scriptsize\,$\pm$\,0.13} & 77.00{\scriptsize\,$\pm$\,0.18} \\
Translation 0.5\%D & 0.47 & 96.38{\scriptsize\,$\pm$\,0.36} & 98.03{\scriptsize\,$\pm$\,0.18} & 97.15{\scriptsize\,$\pm$\,0.16} & 76.82{\scriptsize\,$\pm$\,0.13} \\
1$^\circ$ + 0.5\%D & 0.47 & 96.38{\scriptsize\,$\pm$\,0.19} & 98.02{\scriptsize\,$\pm$\,0.09} & 97.19{\scriptsize\,$\pm$\,0.13} & 76.97{\scriptsize\,$\pm$\,0.17}$^\dagger$ \\
Rotation 3$^\circ$ & 0.57 & 96.33{\scriptsize\,$\pm$\,0.25} & 97.99{\scriptsize\,$\pm$\,0.11} & 97.18{\scriptsize\,$\pm$\,0.14} & 76.96{\scriptsize\,$\pm$\,0.15}$^\dagger$ \\
Translation 1\%D & 0.67 & 96.45{\scriptsize\,$\pm$\,0.27} & 98.06{\scriptsize\,$\pm$\,0.14} & 97.11{\scriptsize\,$\pm$\,0.17} & 76.87{\scriptsize\,$\pm$\,0.14}$^\dagger$ \\
3$^\circ$ + 1\%D & 0.76 & 96.51{\scriptsize\,$\pm$\,0.31} & 98.07{\scriptsize\,$\pm$\,0.16} & 97.17{\scriptsize\,$\pm$\,0.17} & 76.93{\scriptsize\,$\pm$\,0.29}$^\dagger$ \\
\bottomrule
\end{tabular}
}

\par\vspace{5pt}\begin{minipage}{\linewidth}\small\color{black} $D$ is the bounding-box diagonal. Surface distance is the median two-way nearest-neighbor RMS distance between a reference and its perturbed copy, divided by that reference's $D$. Translation levels use the source-object $D$. $^\dagger$ In the four largest Anomaly-ShapeNet settings, 1, 9, 15 and 24 of the 1,280 sampled regions yield no usable pattern (no point with a valid match in all three references, or an all-zero pattern). These settings were rerun with only those regions replaced by the next candidate region; all other regions and the strength rule are unchanged.\end{minipage}

\end{table}

\subsection{Normal-Geometry Components}
Table~\ref{tab:discussionA} changes the covariance, likelihood or distance statistic one at a time. The Euclidean distance uses the same calibration as the normal model. The refinement comparison starts from the same likelihood-fitting model.

\renewcommand{\thetable}{A}
\begin{table}[!htbp]
\centering
\caption{\textcolor{black}{Components of the normal-geometry branch.}}\label{tab:discussionA}
{\color{black}\renewcommand{\thetable}{A}\fontsize{8}{9.5}\selectfont
\setlength{\tabcolsep}{3pt}
\renewcommand{\arraystretch}{1.12}
\begin{tabular}{@{}llrrrr@{}}
\toprule
Variant & Output & O-AUROC & O-AP & P-AUROC & P-AP \\
\midrule
\multicolumn{6}{@{}l}{\textit{Real3D-AD}} \\
\rowcolor{MethodRow}
Baseline & Normal only & 88.54\phantom{{\scriptsize\,$\pm$\,0.00}} & 87.04\phantom{{\scriptsize\,$\pm$\,0.00}} & 92.68\phantom{{\scriptsize\,$\pm$\,0.00}} & 42.58\phantom{{\scriptsize\,$\pm$\,0.00}} \\
\rowcolor{MethodRow}
 & With head & 91.28{\scriptsize\,$\pm$\,0.12} & 89.59{\scriptsize\,$\pm$\,0.05} & 95.99{\scriptsize\,$\pm$\,0.06} & 52.18{\scriptsize\,$\pm$\,0.74} \\
Isotropic variance & Normal only & 88.49\phantom{{\scriptsize\,$\pm$\,0.00}} & 87.03\phantom{{\scriptsize\,$\pm$\,0.00}} & 92.47\phantom{{\scriptsize\,$\pm$\,0.00}} & 42.64\phantom{{\scriptsize\,$\pm$\,0.00}} \\
 & With head & 90.56{\scriptsize\,$\pm$\,0.10} & 88.74{\scriptsize\,$\pm$\,0.08} & 95.81{\scriptsize\,$\pm$\,0.00} & 52.54{\scriptsize\,$\pm$\,0.18} \\
Nearest reference & Normal only & 88.55\phantom{{\scriptsize\,$\pm$\,0.00}} & 87.07\phantom{{\scriptsize\,$\pm$\,0.00}} & 92.57\phantom{{\scriptsize\,$\pm$\,0.00}} & 42.61\phantom{{\scriptsize\,$\pm$\,0.00}} \\
 & With head & 91.34{\scriptsize\,$\pm$\,0.08} & 89.58{\scriptsize\,$\pm$\,0.02} & 95.72{\scriptsize\,$\pm$\,0.16} & 51.52{\scriptsize\,$\pm$\,0.44} \\
Euclidean readout & Normal only & 88.54\phantom{{\scriptsize\,$\pm$\,0.00}} & 87.06\phantom{{\scriptsize\,$\pm$\,0.00}} & 92.51\phantom{{\scriptsize\,$\pm$\,0.00}} & 42.65\phantom{{\scriptsize\,$\pm$\,0.00}} \\
 & With head & 91.39{\scriptsize\,$\pm$\,0.13} & 89.66{\scriptsize\,$\pm$\,0.05} & 96.02{\scriptsize\,$\pm$\,0.07} & 52.36{\scriptsize\,$\pm$\,0.72} \\
Fixed covariance & Normal only & 88.54\phantom{{\scriptsize\,$\pm$\,0.00}} & 87.06\phantom{{\scriptsize\,$\pm$\,0.00}} & 92.51\phantom{{\scriptsize\,$\pm$\,0.00}} & 42.65\phantom{{\scriptsize\,$\pm$\,0.00}} \\
 & With head & 84.55{\scriptsize\,$\pm$\,5.98} & 83.29{\scriptsize\,$\pm$\,5.14} & 78.02{\scriptsize\,$\pm$\,14.69} & 31.85{\scriptsize\,$\pm$\,13.60} \\
Without refinement & Normal only & 79.25\phantom{{\scriptsize\,$\pm$\,0.00}} & 78.11\phantom{{\scriptsize\,$\pm$\,0.00}} & 91.54\phantom{{\scriptsize\,$\pm$\,0.00}} & 34.90\phantom{{\scriptsize\,$\pm$\,0.00}} \\
 & With head & 88.30{\scriptsize\,$\pm$\,0.30} & 86.53{\scriptsize\,$\pm$\,0.13} & 95.22{\scriptsize\,$\pm$\,0.24} & 48.48{\scriptsize\,$\pm$\,1.36} \\
Retrained control & Normal only & 88.54\phantom{{\scriptsize\,$\pm$\,0.00}} & 87.04\phantom{{\scriptsize\,$\pm$\,0.00}} & 92.68\phantom{{\scriptsize\,$\pm$\,0.00}} & 42.58\phantom{{\scriptsize\,$\pm$\,0.00}} \\
 & With head & 91.36{\scriptsize\,$\pm$\,0.04} & 89.74{\scriptsize\,$\pm$\,0.07} & 95.84{\scriptsize\,$\pm$\,0.08} & 52.01{\scriptsize\,$\pm$\,0.45} \\
\midrule
\multicolumn{6}{@{}l}{\textit{Anomaly-ShapeNet}} \\
\rowcolor{MethodRow}
Baseline & Normal only & 96.12\phantom{{\scriptsize\,$\pm$\,0.00}} & 97.95\phantom{{\scriptsize\,$\pm$\,0.00}} & 96.94\phantom{{\scriptsize\,$\pm$\,0.00}} & 73.73\phantom{{\scriptsize\,$\pm$\,0.00}} \\
\rowcolor{MethodRow}
 & With head & 96.37{\scriptsize\,$\pm$\,0.18} & 98.00{\scriptsize\,$\pm$\,0.09} & 97.16{\scriptsize\,$\pm$\,0.12} & 76.82{\scriptsize\,$\pm$\,0.17} \\
Isotropic variance & Normal only & 95.56\phantom{{\scriptsize\,$\pm$\,0.00}} & 97.64\phantom{{\scriptsize\,$\pm$\,0.00}} & 96.72\phantom{{\scriptsize\,$\pm$\,0.00}} & 75.46\phantom{{\scriptsize\,$\pm$\,0.00}} \\
 & With head & 96.26{\scriptsize\,$\pm$\,0.10} & 97.98{\scriptsize\,$\pm$\,0.05} & 96.96{\scriptsize\,$\pm$\,0.09} & 76.49{\scriptsize\,$\pm$\,0.20} \\
Nearest reference & Normal only & 96.33\phantom{{\scriptsize\,$\pm$\,0.00}} & 98.05\phantom{{\scriptsize\,$\pm$\,0.00}} & 97.11\phantom{{\scriptsize\,$\pm$\,0.00}} & 75.47\phantom{{\scriptsize\,$\pm$\,0.00}} \\
 & With head & 96.40{\scriptsize\,$\pm$\,0.13} & 98.07{\scriptsize\,$\pm$\,0.05} & 97.30{\scriptsize\,$\pm$\,0.10} & 77.07{\scriptsize\,$\pm$\,0.17} \\
Euclidean readout & Normal only & 95.58\phantom{{\scriptsize\,$\pm$\,0.00}} & 97.65\phantom{{\scriptsize\,$\pm$\,0.00}} & 96.75\phantom{{\scriptsize\,$\pm$\,0.00}} & 75.60\phantom{{\scriptsize\,$\pm$\,0.00}} \\
 & With head & 96.10{\scriptsize\,$\pm$\,0.28} & 97.88{\scriptsize\,$\pm$\,0.10} & 97.12{\scriptsize\,$\pm$\,0.05} & 76.81{\scriptsize\,$\pm$\,0.13} \\
Fixed covariance & Normal only & 95.58\phantom{{\scriptsize\,$\pm$\,0.00}} & 97.65\phantom{{\scriptsize\,$\pm$\,0.00}} & 96.75\phantom{{\scriptsize\,$\pm$\,0.00}} & 75.60\phantom{{\scriptsize\,$\pm$\,0.00}} \\
 & With head & 94.87{\scriptsize\,$\pm$\,0.07} & 96.93{\scriptsize\,$\pm$\,0.55} & 95.45{\scriptsize\,$\pm$\,0.64} & 73.47{\scriptsize\,$\pm$\,1.20} \\
\bottomrule
\end{tabular}
}

\par\vspace{5pt}\begin{minipage}{\linewidth}\small\color{black} Each variant uses one normal model. Results with an anomaly-scoring head summarize three head-training seeds. The two retrained variants and the no-refinement model use a matched control with P-AP $52.01\pm0.45$ on Real3D-AD. The baseline is $52.18\pm0.74$. Refinement adds normal-only training updates.\end{minipage}

\end{table}

\subsection{Strength and Geometric Sensitivity}
Tables~\ref{tab:discussionB} and~\ref{tab:discussionE} vary one setting at a time while holding the remaining settings fixed. Section~3.2 summarizes Table~\ref{tab:discussionB}.

\renewcommand{\thetable}{B}
\begin{table}[!htbp]
\centering
\caption{\textcolor{black}{Sensitivity to deformation strength.}}\label{tab:discussionB}
{\color{black}\renewcommand{\thetable}{B}\fontsize{8}{9.5}\selectfont
\setlength{\tabcolsep}{3pt}
\renewcommand{\arraystretch}{1.12}
\begin{tabular}{@{}lrrrr@{}}
\toprule
Setting & O-AUROC & O-AP & P-AUROC & P-AP \\
\midrule
\multicolumn{5}{@{}l}{\textit{Real3D-AD}} \\
\rowcolor{MethodRow}
Baseline & 91.28{\scriptsize\,$\pm$\,0.12} & 89.59{\scriptsize\,$\pm$\,0.05} & 95.99{\scriptsize\,$\pm$\,0.06} & 52.18{\scriptsize\,$\pm$\,0.74} \\
Increments halved & 91.35{\scriptsize\,$\pm$\,0.43} & 89.68{\scriptsize\,$\pm$\,0.23} & 95.90{\scriptsize\,$\pm$\,0.19} & 52.21{\scriptsize\,$\pm$\,1.49} \\
Increments doubled & 91.31{\scriptsize\,$\pm$\,0.10} & 89.36{\scriptsize\,$\pm$\,0.21} & 96.25{\scriptsize\,$\pm$\,0.13} & 52.91{\scriptsize\,$\pm$\,0.46} \\
Outer percentile 95 & 91.35{\scriptsize\,$\pm$\,0.28} & 89.59{\scriptsize\,$\pm$\,0.11} & 95.99{\scriptsize\,$\pm$\,0.12} & 52.45{\scriptsize\,$\pm$\,1.03} \\
Outer percentile 99.9 & 91.22{\scriptsize\,$\pm$\,0.07} & 89.59{\scriptsize\,$\pm$\,0.12} & 95.94{\scriptsize\,$\pm$\,0.13} & 51.95{\scriptsize\,$\pm$\,0.83} \\
Dataset-level & 91.33{\scriptsize\,$\pm$\,0.32} & 89.61{\scriptsize\,$\pm$\,0.20} & 96.14{\scriptsize\,$\pm$\,0.15} & 52.17{\scriptsize\,$\pm$\,0.97} \\
Increments only & 91.20{\scriptsize\,$\pm$\,0.40} & 89.88{\scriptsize\,$\pm$\,0.22} & 95.64{\scriptsize\,$\pm$\,0.23} & 50.88{\scriptsize\,$\pm$\,1.24} \\
\midrule
\multicolumn{5}{@{}l}{\textit{Anomaly-ShapeNet}} \\
\rowcolor{MethodRow}
Baseline & 96.37{\scriptsize\,$\pm$\,0.18} & 98.00{\scriptsize\,$\pm$\,0.09} & 97.16{\scriptsize\,$\pm$\,0.12} & 76.82{\scriptsize\,$\pm$\,0.17} \\
Increments halved & 96.30{\scriptsize\,$\pm$\,0.18} & 97.97{\scriptsize\,$\pm$\,0.09} & 97.21{\scriptsize\,$\pm$\,0.06} & 76.94{\scriptsize\,$\pm$\,0.06} \\
Increments doubled & 96.34{\scriptsize\,$\pm$\,0.22} & 97.97{\scriptsize\,$\pm$\,0.11} & 97.15{\scriptsize\,$\pm$\,0.13} & 76.86{\scriptsize\,$\pm$\,0.24} \\
Outer percentile 95 & 96.33{\scriptsize\,$\pm$\,0.20} & 97.99{\scriptsize\,$\pm$\,0.09} & 97.17{\scriptsize\,$\pm$\,0.12} & 76.83{\scriptsize\,$\pm$\,0.18} \\
Outer percentile 99.9 & 96.35{\scriptsize\,$\pm$\,0.26} & 97.99{\scriptsize\,$\pm$\,0.13} & 97.17{\scriptsize\,$\pm$\,0.15} & 76.88{\scriptsize\,$\pm$\,0.21} \\
Dataset-level & 96.34{\scriptsize\,$\pm$\,0.22} & 98.00{\scriptsize\,$\pm$\,0.10} & 97.20{\scriptsize\,$\pm$\,0.11} & 76.89{\scriptsize\,$\pm$\,0.15} \\
Increments only & 96.31{\scriptsize\,$\pm$\,0.29} & 97.99{\scriptsize\,$\pm$\,0.12} & 97.19{\scriptsize\,$\pm$\,0.12} & 76.81{\scriptsize\,$\pm$\,0.19} \\
\bottomrule
\end{tabular}
}

\par\vspace{5pt}\begin{minipage}{\linewidth}\small\color{black} The default outer percentile is 99, and the within-region percentile is 95. Both datasets use the same increments.\end{minipage}

\end{table}

\renewcommand{\thetable}{E}
\begin{table}[!htbp]
\centering
\caption{\textcolor{black}{Sensitivity to region size, geometry scale and normal-only refinement.}}\label{tab:discussionE}
{\color{black}\renewcommand{\thetable}{E}\fontsize{8}{9.5}\selectfont
\setlength{\tabcolsep}{3pt}
\renewcommand{\arraystretch}{1.12}
\begin{tabular}{@{}lrrrr@{}}
\toprule
Setting & O-AUROC & O-AP & P-AUROC & P-AP \\
\midrule
\multicolumn{5}{@{}l}{\textit{Real3D-AD}} \\
\rowcolor{MethodRow}
Baseline (512 points) & 91.28{\scriptsize\,$\pm$\,0.12} & 89.59{\scriptsize\,$\pm$\,0.05} & 95.99{\scriptsize\,$\pm$\,0.06} & 52.18{\scriptsize\,$\pm$\,0.74} \\
Region: 128 points & 91.91{\scriptsize\,$\pm$\,0.14} & 89.61{\scriptsize\,$\pm$\,0.14} & 96.45{\scriptsize\,$\pm$\,0.06} & 53.60{\scriptsize\,$\pm$\,0.20} \\
Region: 256 points & 91.72{\scriptsize\,$\pm$\,0.02} & 89.63{\scriptsize\,$\pm$\,0.08} & 96.31{\scriptsize\,$\pm$\,0.03} & 53.52{\scriptsize\,$\pm$\,0.21} \\
Region: 1,024 points & 90.85{\scriptsize\,$\pm$\,0.02} & 89.41{\scriptsize\,$\pm$\,0.14} & 95.65{\scriptsize\,$\pm$\,0.09} & 50.60{\scriptsize\,$\pm$\,0.86} \\
Matched baseline & 91.36{\scriptsize\,$\pm$\,0.04} & 89.74{\scriptsize\,$\pm$\,0.07} & 95.84{\scriptsize\,$\pm$\,0.08} & 52.01{\scriptsize\,$\pm$\,0.45} \\
Geometry scale halved & 88.35{\scriptsize\,$\pm$\,0.03} & 87.14{\scriptsize\,$\pm$\,0.14} & 94.22{\scriptsize\,$\pm$\,0.09} & 44.09{\scriptsize\,$\pm$\,0.59} \\
Geometry scale doubled & 91.31{\scriptsize\,$\pm$\,0.17} & 89.29{\scriptsize\,$\pm$\,0.06} & 95.44{\scriptsize\,$\pm$\,0.07} & 51.15{\scriptsize\,$\pm$\,1.01} \\
Without refinement & 88.30{\scriptsize\,$\pm$\,0.30} & 86.53{\scriptsize\,$\pm$\,0.13} & 95.22{\scriptsize\,$\pm$\,0.24} & 48.48{\scriptsize\,$\pm$\,1.36} \\
With refinement & 91.36{\scriptsize\,$\pm$\,0.04} & 89.74{\scriptsize\,$\pm$\,0.07} & 95.84{\scriptsize\,$\pm$\,0.08} & 52.01{\scriptsize\,$\pm$\,0.45} \\
\midrule
\multicolumn{5}{@{}l}{\textit{Anomaly-ShapeNet}} \\
\rowcolor{MethodRow}
Baseline (512 points) & 96.37{\scriptsize\,$\pm$\,0.18} & 98.00{\scriptsize\,$\pm$\,0.09} & 97.16{\scriptsize\,$\pm$\,0.12} & 76.82{\scriptsize\,$\pm$\,0.17} \\
Region: 128 points & \textemdash & \textemdash & \textemdash & \textemdash \\
Region: 256 points & 96.27{\scriptsize\,$\pm$\,0.23} & 97.94{\scriptsize\,$\pm$\,0.12} & 97.11{\scriptsize\,$\pm$\,0.18} & 76.82{\scriptsize\,$\pm$\,0.38} \\
Region: 1,024 points & 96.42{\scriptsize\,$\pm$\,0.20} & 98.04{\scriptsize\,$\pm$\,0.11} & 97.21{\scriptsize\,$\pm$\,0.12} & 76.84{\scriptsize\,$\pm$\,0.16} \\
Geometry scale halved & 96.20{\scriptsize\,$\pm$\,0.41} & 97.86{\scriptsize\,$\pm$\,0.26} & 96.70{\scriptsize\,$\pm$\,0.52} & 76.53{\scriptsize\,$\pm$\,0.41} \\
Geometry scale doubled & 95.61{\scriptsize\,$\pm$\,0.13} & 97.67{\scriptsize\,$\pm$\,0.04} & 96.95{\scriptsize\,$\pm$\,0.15} & 76.37{\scriptsize\,$\pm$\,0.11} \\
With added refinement & 96.22{\scriptsize\,$\pm$\,0.09} & 97.95{\scriptsize\,$\pm$\,0.04} & 97.40{\scriptsize\,$\pm$\,0.10} & 77.02{\scriptsize\,$\pm$\,0.14} \\
\bottomrule
\end{tabular}
}

\par\vspace{5pt}\begin{minipage}{\linewidth}\small\color{black} The geometry scale is the 75th percentile of normal-to-reference distances on Real3D-AD; the same value, $\sigma_0=0.0062600793$, is used on Anomaly-ShapeNet. Scale and refinement controls use matched normal models. The default setting uses 512 points. The 128-point setting was not run on Anomaly-ShapeNet.\end{minipage}

\end{table}

\subsection{Perlin Comparisons}
Table~\ref{tab:discussionC} reports two comparisons under the fixed NOVA detector, together with the mixed training set; the lower block of Table~2 repeats its NOVA and Perlin rows. This section gives the generator settings, deformation statistics and the region-size study. Perlin Raise uses its published target ratio of 0.3, strength of 0.4, radius range of 0.75--1.5, positive lift and largest connected cluster. Lengths are expressed in units of the local neighborhood size to adapt the generator to object surfaces. This comparison uses its own region selection and amplitude. The pattern comparison places a Perlin pattern in NOVA regions with the same boundary taper and strength rule.

\renewcommand{\thetable}{C}
\begin{table}[!htbp]
\centering
\caption{\textcolor{black}{Perlin Raise and Perlin pattern comparisons under the fixed NOVA detector.}}\label{tab:discussionC}
{\color{black}\renewcommand{\thetable}{C}\fontsize{8}{9.5}\selectfont
\setlength{\tabcolsep}{3pt}
\renewcommand{\arraystretch}{1.12}
\begin{tabular}{@{}lrrrr@{}}
\toprule
Generator & O-AUROC & O-AP & P-AUROC & P-AP \\
\midrule
\multicolumn{5}{@{}l}{\textit{Real3D-AD}} \\
\rowcolor{MethodRow}
NOVA & 91.28{\scriptsize\,$\pm$\,0.12} & 89.59{\scriptsize\,$\pm$\,0.05} & 95.99{\scriptsize\,$\pm$\,0.06} & 52.18{\scriptsize\,$\pm$\,0.74} \\
Perlin pattern, NOVA regions and strength & 91.27{\scriptsize\,$\pm$\,0.15} & 89.88{\scriptsize\,$\pm$\,0.11} & 95.67{\scriptsize\,$\pm$\,0.10} & 50.91{\scriptsize\,$\pm$\,0.44} \\
Perlin Raise, published settings & 92.34{\scriptsize\,$\pm$\,0.18} & 90.07{\scriptsize\,$\pm$\,0.12} & 96.60{\scriptsize\,$\pm$\,0.13} & 54.30{\scriptsize\,$\pm$\,0.34} \\
NOVA + Perlin Raise, 16 pairs each & 92.60{\scriptsize\,$\pm$\,0.11} & 90.33{\scriptsize\,$\pm$\,0.02} & 96.56{\scriptsize\,$\pm$\,0.08} & 54.34{\scriptsize\,$\pm$\,0.32} \\
\midrule
\multicolumn{5}{@{}l}{\textit{Anomaly-ShapeNet}} \\
\rowcolor{MethodRow}
NOVA & 96.37{\scriptsize\,$\pm$\,0.18} & 98.00{\scriptsize\,$\pm$\,0.09} & 97.16{\scriptsize\,$\pm$\,0.12} & 76.82{\scriptsize\,$\pm$\,0.17} \\
Perlin pattern, NOVA regions and strength & 96.61{\scriptsize\,$\pm$\,0.08} & 98.09{\scriptsize\,$\pm$\,0.04} & 97.61{\scriptsize\,$\pm$\,0.00} & 77.86{\scriptsize\,$\pm$\,0.18} \\
Perlin Raise, published settings & 96.20{\scriptsize\,$\pm$\,0.06} & 97.94{\scriptsize\,$\pm$\,0.02} & 97.40{\scriptsize\,$\pm$\,0.02} & 77.36{\scriptsize\,$\pm$\,0.10} \\
\bottomrule
\end{tabular}
}

\par\vspace{5pt}\begin{minipage}{\linewidth}\small\color{black} The published Perlin Raise settings retain their own region selection and amplitude. The Perlin pattern control uses NOVA regions, boundary taper and strength. Object scores are the maximum of the point anomaly map. All rows summarize three head-training seeds.\end{minipage}

\end{table}

With regions and strength matched, the NOVA pattern has 1.27 percentage points higher P-AP than the Perlin pattern on Real3D-AD. Perlin Raise with its published settings reaches 54.30 P-AP on Real3D-AD and 77.36 on Anomaly-ShapeNet, against 52.18 and 76.82 for the default NOVA setting, and training on both kinds of samples gives 92.60 O-AUROC and 54.34 P-AP on Real3D-AD, the highest O-AUROC among these settings. On Anomaly-ShapeNet the generators lie within about one percentage point of each other. Figure F7 shows the differences by category. Table~\ref{tab:discussionJ} reports deformation size and direction for both generators.

\renewcommand{\thetable}{J}
\begin{table}[!htbp]
\centering
\caption{\textcolor{black}{Deformation statistics with equal category weights.}}\label{tab:discussionJ}
{\color{black}\renewcommand{\thetable}{J}\fontsize{8}{9.5}\selectfont
\setlength{\tabcolsep}{3pt}
\renewcommand{\arraystretch}{1.12}
\begin{tabular}{@{}lrrrr@{}}
\toprule
Generator & Moved points & Max. ($\ell$) & RMS ($\ell$) & Outward (\%) \\
\midrule
\multicolumn{5}{@{}l}{\textit{Real3D-AD}} \\
Perlin Raise & 32.50 & 1.78 & 1.02 & 100.00 \\
NOVA, 512 points & 272.00 & 1.92 & 0.70 & 50.35 \\
NOVA, 256 points & 135.00 & 1.87 & 0.70 & 50.00 \\
\midrule
\multicolumn{5}{@{}l}{\textit{Anomaly-ShapeNet}} \\
Perlin Raise & 11.00 & 1.48 & 0.94 & 100.00 \\
NOVA, 512 points & 207.50 & 1.51 & 0.55 & 50.00 \\
NOVA, 256 points & 101.00 & 1.50 & 0.56 & 50.49 \\
\bottomrule
\end{tabular}
}

\par\vspace{5pt}\begin{minipage}{\linewidth}\small\color{black} Values are medians with equal category weights. Maxima and RMS displacement use the points whose coordinates change and are measured in local point spacings $\ell$. The spacing at each point is the median distance to its 24 nearest neighbors. Outward is the fraction of displaced points with positive displacement along their oriented normal. The 512-point NOVA setting is used in the main text.\end{minipage}

\end{table}

\renewcommand{\thetable}{K}
\begin{table}[!htbp]
\centering
\caption{\textcolor{black}{Region size and increments on Real3D-AD.}}\label{tab:discussionK}
{\color{black}\renewcommand{\thetable}{K}\fontsize{8}{9.5}\selectfont
\setlength{\tabcolsep}{3pt}
\renewcommand{\arraystretch}{1.12}
\begin{tabular}{@{}llcrrrr@{}}
\toprule
Region & Pattern & Increments & O-AUROC & O-AP & P-AUROC & P-AP \\
\midrule
\rowcolor{MethodRow}
512 & NOVA & $\Delta$ & 91.28{\scriptsize\,$\pm$\,0.12} & 89.59{\scriptsize\,$\pm$\,0.05} & 95.99{\scriptsize\,$\pm$\,0.06} & 52.18{\scriptsize\,$\pm$\,0.74} \\
 & Perlin pattern & $\Delta$ & 91.27{\scriptsize\,$\pm$\,0.15} & 89.88{\scriptsize\,$\pm$\,0.11} & 95.67{\scriptsize\,$\pm$\,0.10} & 50.91{\scriptsize\,$\pm$\,0.44} \\
 & NOVA & $2\Delta$ & 91.31{\scriptsize\,$\pm$\,0.10} & 89.36{\scriptsize\,$\pm$\,0.21} & 96.25{\scriptsize\,$\pm$\,0.13} & 52.91{\scriptsize\,$\pm$\,0.46} \\
\addlinespace[3pt]
256 & NOVA & $\Delta$ & 91.72{\scriptsize\,$\pm$\,0.02} & 89.63{\scriptsize\,$\pm$\,0.08} & 96.31{\scriptsize\,$\pm$\,0.03} & 53.52{\scriptsize\,$\pm$\,0.21} \\
 & Perlin pattern & $\Delta$ & 91.79{\scriptsize\,$\pm$\,0.22} & 90.02{\scriptsize\,$\pm$\,0.15} & 96.00{\scriptsize\,$\pm$\,0.16} & 52.53{\scriptsize\,$\pm$\,0.69} \\
 & NOVA & $2\Delta$ & 91.64{\scriptsize\,$\pm$\,0.06} & 89.46{\scriptsize\,$\pm$\,0.11} & 96.46{\scriptsize\,$\pm$\,0.08} & 53.54{\scriptsize\,$\pm$\,0.27} \\
\addlinespace[3pt]
128 & NOVA & $\Delta$ & 91.91{\scriptsize\,$\pm$\,0.14} & 89.61{\scriptsize\,$\pm$\,0.14} & 96.45{\scriptsize\,$\pm$\,0.06} & 53.60{\scriptsize\,$\pm$\,0.20} \\
 & Perlin pattern & $\Delta$ & 91.91{\scriptsize\,$\pm$\,0.12} & 89.87{\scriptsize\,$\pm$\,0.02} & 96.00{\scriptsize\,$\pm$\,0.07} & 53.17{\scriptsize\,$\pm$\,0.36} \\
 & NOVA & $2\Delta$ & 91.81{\scriptsize\,$\pm$\,0.19} & 89.31{\scriptsize\,$\pm$\,0.25} & 96.51{\scriptsize\,$\pm$\,0.12} & 53.18{\scriptsize\,$\pm$\,0.38} \\
\addlinespace[3pt]
64 & NOVA & $\Delta$ & 91.40{\scriptsize\,$\pm$\,0.41} & 89.04{\scriptsize\,$\pm$\,0.34} & 95.68{\scriptsize\,$\pm$\,1.63} & 51.34{\scriptsize\,$\pm$\,3.54} \\
 & NOVA & $2\Delta$ & 90.50{\scriptsize\,$\pm$\,0.49} & 87.91{\scriptsize\,$\pm$\,0.48} & 95.50{\scriptsize\,$\pm$\,1.24} & 49.41{\scriptsize\,$\pm$\,3.38} \\
\bottomrule
\end{tabular}
}

\par\vspace{5pt}\begin{minipage}{\linewidth}\small\color{black} The default setting uses 512 points and increments $\Delta$. These settings were run after the Perlin Raise comparison. Each Perlin row uses the same regions and strength rule as the NOVA row with the same region size and increments.\end{minipage}

\end{table}

At region sizes of 512, 256 and 128 points, the NOVA pattern has 1.27, 0.99 and 0.44 percentage points higher P-AP than the Perlin pattern with the same regions and strength (Table~\ref{tab:discussionK}); the difference narrows as the region shrinks. Across the four 128--256-point NOVA settings, P-AP ranges from 53.2 to 53.6\%, which is 1.0--1.4 percentage points above the default 512-point setting and recovers about two thirds of the difference to Perlin Raise. The 64-point settings vary strongly across head-training seeds.

The mixed training set takes the first 16 pairs from each of the NOVA and Perlin Raise synthesis pools for each category (Table~\ref{tab:discussionC}). Its point-level metrics are comparable to Perlin Raise alone. O-AUROC and O-AP are higher by 0.25 and 0.26 percentage points, respectively.

\subsection{Loss and Freezing Controls}
Table~\ref{tab:discussionD} compares point-wise BCE with paired ranking and joint training with a frozen normal branch.

\renewcommand{\thetable}{D}
\begin{table}[!htbp]
\centering
\caption{\textcolor{black}{Loss and freezing controls.}}\label{tab:discussionD}
{\color{black}\renewcommand{\thetable}{D}\fontsize{8}{9.5}\selectfont
\setlength{\tabcolsep}{3pt}
\renewcommand{\arraystretch}{1.12}
\begin{tabular}{@{}lrrrr@{}}
\toprule
Training setting & O-AUROC & O-AP & P-AUROC & P-AP \\
\midrule
\multicolumn{5}{@{}l}{\textit{Real3D-AD}} \\
\rowcolor{MethodRow}
Ranking, frozen & 91.28{\scriptsize\,$\pm$\,0.12} & 89.59{\scriptsize\,$\pm$\,0.05} & 95.99{\scriptsize\,$\pm$\,0.06} & 52.18{\scriptsize\,$\pm$\,0.74} \\
BCE, frozen & 91.41{\scriptsize\,$\pm$\,0.09} & 89.60{\scriptsize\,$\pm$\,0.04} & 96.08{\scriptsize\,$\pm$\,0.02} & 52.89{\scriptsize\,$\pm$\,0.51} \\
Ranking, joint & 86.60{\scriptsize\,$\pm$\,0.22} & 85.34{\scriptsize\,$\pm$\,0.21} & 93.76{\scriptsize\,$\pm$\,0.28} & 41.00{\scriptsize\,$\pm$\,0.79} \\
\midrule
\multicolumn{5}{@{}l}{\textit{Anomaly-ShapeNet}} \\
\rowcolor{MethodRow}
Ranking, frozen & 96.37{\scriptsize\,$\pm$\,0.18} & 98.00{\scriptsize\,$\pm$\,0.09} & 97.16{\scriptsize\,$\pm$\,0.12} & 76.82{\scriptsize\,$\pm$\,0.17} \\
BCE, frozen & 96.37{\scriptsize\,$\pm$\,0.25} & 97.98{\scriptsize\,$\pm$\,0.14} & 97.09{\scriptsize\,$\pm$\,0.18} & 76.79{\scriptsize\,$\pm$\,0.08} \\
Ranking, joint & 96.26{\scriptsize\,$\pm$\,0.06} & 97.93{\scriptsize\,$\pm$\,0.01} & 97.46{\scriptsize\,$\pm$\,0.01} & 76.26{\scriptsize\,$\pm$\,0.09} \\
\bottomrule
\end{tabular}
}

\par\vspace{5pt}\begin{minipage}{\linewidth}\small\color{black} Loss comparisons share the normal features, synthetic pairs, anomaly-scoring head, displacement weights and training budget. Joint and frozen training start from the same weights. Joint training also updates the normal branch with the anomaly objective.\end{minipage}

\end{table}

\subsection{Alignment Error and Reference Coverage}
We apply alignment residuals estimated from normal training scans to the test objects and keep the detector fixed. Table~\ref{tab:discussionF} reports large-loss frequencies. Figures F1--F5 show individual cases and anomaly maps. Figure~F6 measures reference coverage and the effect of removing one reference. Normal test objects are grouped within each category by their surface distance to the nearest reference after local trimmed ICP, and the detector receives the original point cloud. Each reference set is calibrated separately on normal training samples, with the object threshold at the 99th percentile of their maximum point scores; false-positive rates therefore correspond to different thresholds, while AUROC and AP do not depend on them.

\renewcommand{\thetable}{F}
\begin{table}[!htbp]
\centering
\caption{\textcolor{black}{Frequency of large P-AP drops under measured alignment errors.}}\label{tab:discussionF}
{\color{black}\renewcommand{\thetable}{F}\fontsize{8}{9.5}\selectfont
\setlength{\tabcolsep}{3pt}
\renewcommand{\arraystretch}{1.12}
\begin{tabular}{@{}lrr@{}}
\toprule
Counting unit & Drop $>5$ points & Drop $>10$ points \\
\midrule
\multicolumn{3}{@{}l}{\textit{Real3D-AD}} \\
Category x residual (seed mean) & 2/108 (1.85\%) & 1/108 (0.93\%) \\
Category x residual x seed & 6/324 (1.85\%) & 3/324 (0.93\%) \\
\midrule
\multicolumn{3}{@{}l}{\textit{Anomaly-ShapeNet}} \\
Category x residual (seed mean) & 11/360 (3.06\%) & 5/360 (1.39\%) \\
Category x residual x seed & 33/1080 (3.06\%) & 17/1080 (1.57\%) \\
\bottomrule
\end{tabular}
}

\par\vspace{5pt}\begin{minipage}{\linewidth}\small\color{black} Each category contributes nine transforms: three source scans and three types of alignment residual. The first row for each dataset averages the three head-training seeds before counting.\end{minipage}

\end{table}

\subsection{Simplification and Computational Cost}
We vary the anomaly-scoring head and the number of synthetic pairs under a fixed update budget (Table~\ref{tab:discussionG}). Table~\ref{tab:discussionI} compares simpler deformation rules. Figures~F9--F11 show all 48 configurations and their cost. MLP widths apply to both hidden layers, and the linear head has no hidden layer.

\renewcommand{\thetable}{G}
\begin{table}[!htbp]
\centering
\caption{\textcolor{black}{Head size, pair count and cost (Real3D-AD / Anomaly-ShapeNet).}}\label{tab:discussionG}
{\color{black}\renewcommand{\thetable}{G}\fontsize{8}{9.5}\selectfont
\setlength{\tabcolsep}{3pt}
\renewcommand{\arraystretch}{1.12}
\begin{tabular}{@{}lrrrrr@{}}
\toprule
Synthesis + head & Pairs & Parameters & P-AP & Head (ms) & Generation (ms) \\
\midrule
\rowcolor{MethodRow}
NOVA + MLP-64 & 32 & 19201 / 19393 & 52.18 / 76.82 & 0.31 / 0.29 & 110.15 / 295.09 \\
NOVA + MLP-64 & 2 & 19201 / 19393 & 52.71 / 77.01 & 0.31 / 0.29 & 6.98 / 16.12 \\
NOVA + MLP-16 & 2 & 4033 / 4081 & 52.44 / 76.53 & 0.23 / 0.21 & 6.98 / 16.12 \\
NOVA + Linear & 2 & 234 / 237 & 49.05 / 75.45 & 0.05 / 0.06 & 6.98 / 16.12 \\
Gaussian + MLP-64 & 2 & 19201 / 19393 & 45.01 / 77.35 & 0.31 / 0.29 & 2.18 / 5.80 \\
\bottomrule
\end{tabular}
}

\par\vspace{5pt}\begin{minipage}{\linewidth}\small\color{black} Every configuration receives 256 updates per category: 2, 4, 8 and 32 pairs use 128, 64, 32 and 8 epochs. Head inference is timed on one A100 with precomputed features. Generation is timed after reference differences are prepared, on CPU for Real3D-AD and GPU for Anomaly-ShapeNet. Feature extraction, calibration and I/O are excluded. Figures F9--F11 report accuracy and cost.\end{minipage}

\end{table}

\renewcommand{\thetable}{I}
\begin{table}[!htbp]
\centering
\caption{\textcolor{black}{Simpler deformation rules under the fixed detector.}}\label{tab:discussionI}
{\color{black}\renewcommand{\thetable}{I}\fontsize{8}{9.5}\selectfont
\setlength{\tabcolsep}{3pt}
\renewcommand{\arraystretch}{1.12}
\begin{tabular}{@{}lrrrr@{\hspace{10pt}}rrrr@{}}
\toprule
& \multicolumn{4}{c}{Real3D-AD} & \multicolumn{4}{c}{Anomaly-ShapeNet} \\
\cmidrule(lr){2-5}\cmidrule(l){6-9}
Deformation rule & O-AUROC & O-AP & P-AUROC & P-AP & O-AUROC & O-AP & P-AUROC & P-AP \\
\midrule
\rowcolor{MethodRow}
NOVA & 91.28 & 89.59 & 95.99 & 52.18 & 96.37 & 98.00 & 97.16 & 76.82 \\
Mean reference difference & 76.72 & 77.78 & 75.22 & 16.55 & 94.76 & 97.07 & 94.63 & 70.48 \\
Single-reference difference & 82.37 & 82.91 & 80.88 & 25.26 & 95.41 & 97.48 & 95.43 & 72.38 \\
RMS-rescaled mean difference & 90.84 & 89.34 & 95.49 & 51.99 & 96.02 & 97.83 & 97.02 & 76.54 \\
\bottomrule
\end{tabular}
}

\par\vspace{5pt}\begin{minipage}{\linewidth}\small\color{black} The rescaled mean difference uses the RMS displacement magnitude of NOVA. The normal model, anomaly-scoring head and training budget remain fixed.\end{minipage}

\end{table}

\renewcommand{\thefigure}{F\arabic{figure}}\renewcommand{\theHfigure}{discussion.\arabic{figure}}\setcounter{figure}{0}

\begin{figure}[p]
\centering
\includegraphics[width=\linewidth]{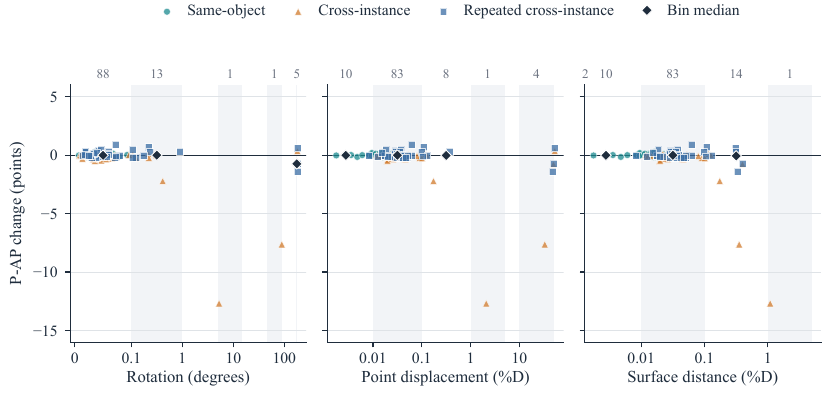}
\caption{\textcolor{black}{Real3D-AD detection under measured alignment errors. Each point is one category--residual combination, averaged over three head-training seeds, plotted against rotation, displacement of corresponding points and two-way nearest-surface distance; \%D is the percentage of the object bounding-box diagonal. Numbers above each panel give the number of cases in each bin, and diamonds mark the median of bins with at least five cases.}}
\vspace{5mm}

\includegraphics[width=\linewidth]{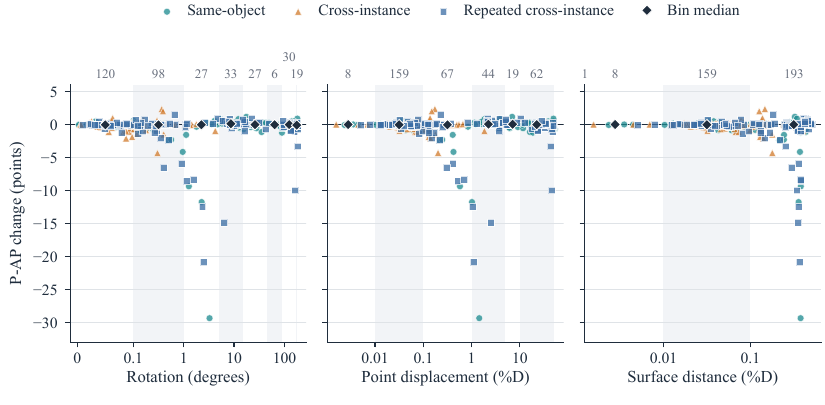}
\caption{\textcolor{black}{Anomaly-ShapeNet detection under measured alignment errors, with the same axes, bins and markers as Figure~F1.}}
\end{figure}

\begin{figure}[p]
\centering
\includegraphics[width=\linewidth]{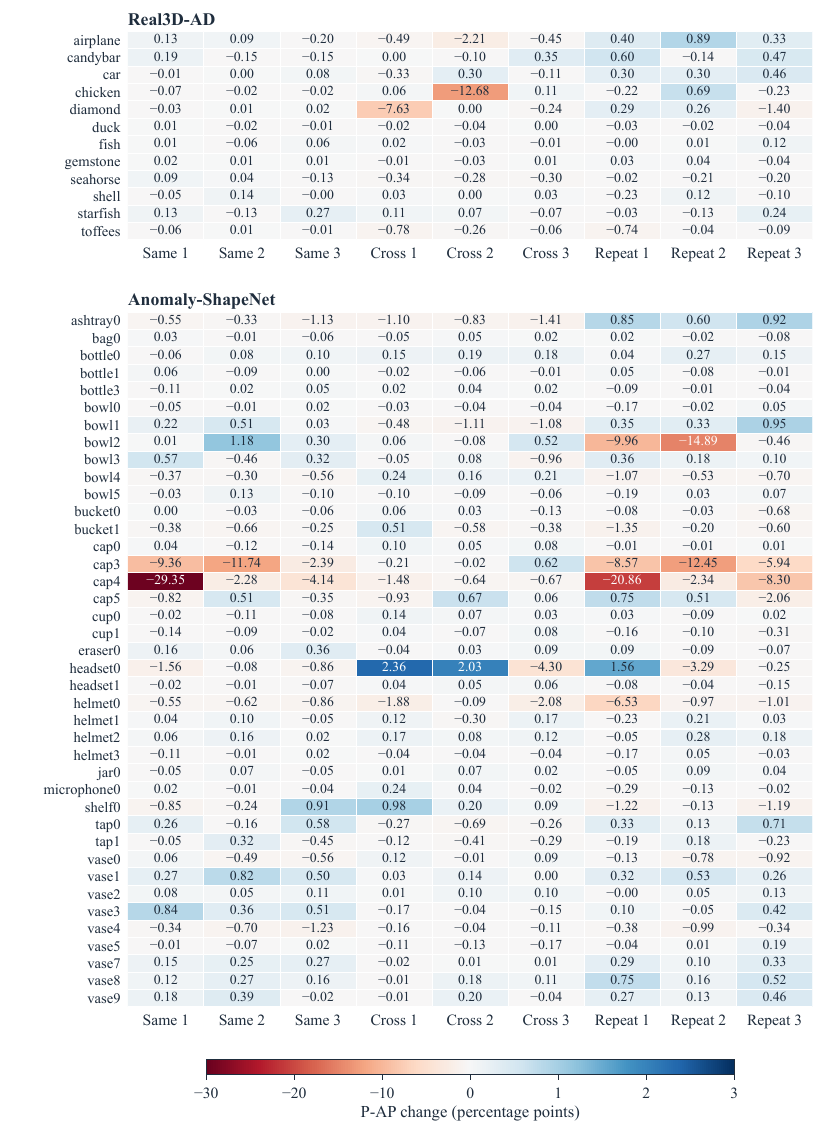}
\caption{\textcolor{black}{P-AP changes for every category and alignment residual, averaged over three head-training seeds. Same, Cross and Repeat denote same-object alignment, cross-instance alignment and repeated cross-instance alignment; indices identify source scans.}}
\end{figure}

\begin{figure}[p]
\centering
\input{sections/appendix_f4_table}
\caption{\textcolor{black}{All 24 residual rotations of at least $170^\circ$, with surface distance and changes in the four metrics (percentage points) averaged over three head-training seeds.}}
\vspace{2mm}

\includegraphics[width=.89\linewidth]{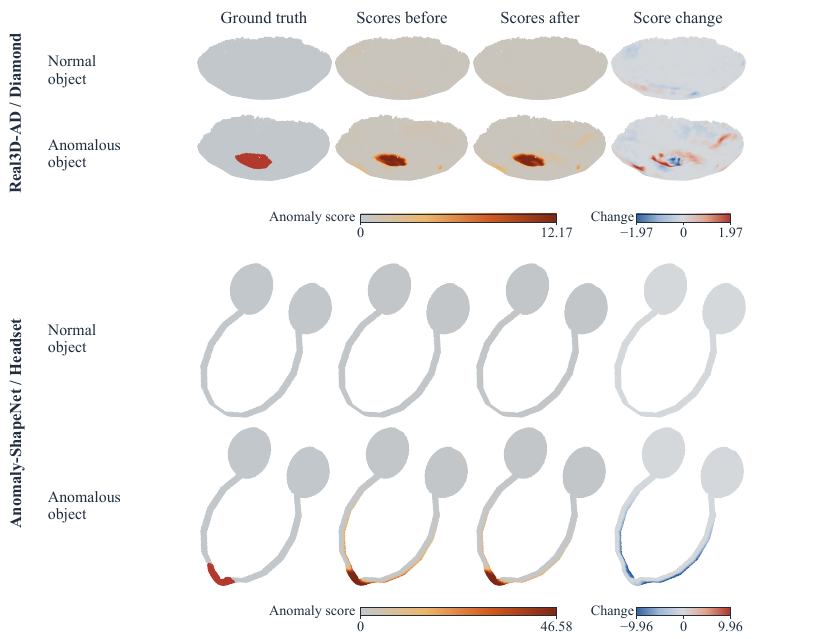}
\caption{\textcolor{black}{Anomaly maps before and after rotation for the largest mean P-AP drop among the near-half-turn cases in each dataset: Diamond (Real3D-AD) and Headset (Anomaly-ShapeNet). Rows show normal and anomalous objects. Scores share a gray-to-red scale within each dataset; changes use a diverging scale centered at zero. The score scale is capped at the 99th percentile of each case. The camera is fixed across columns.}}
\end{figure}

\begin{figure}[p]
\centering
\includegraphics[width=.95\linewidth]{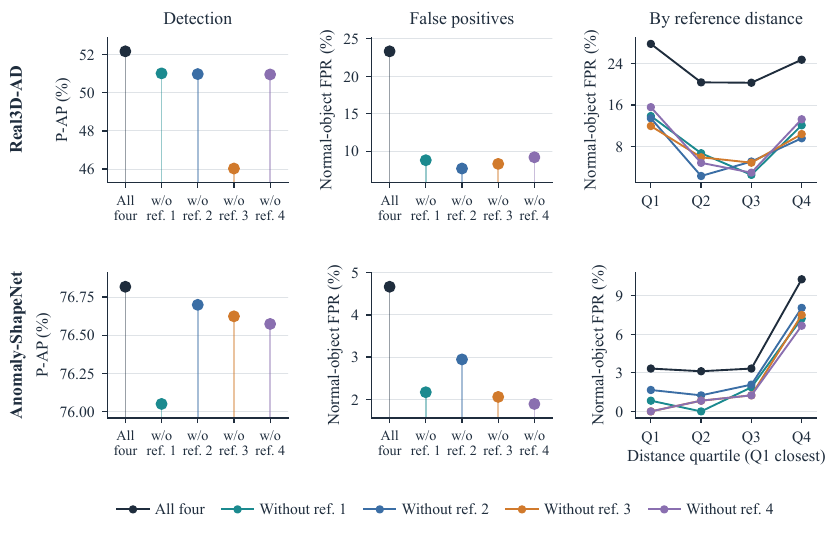}
\caption{\textcolor{black}{Reference coverage and false positives. Left and middle: P-AP and normal-object false-positive rate with all four references and with one reference removed. Right: false-positive rate by quartile of the surface distance from a normal test object to its closest reference, formed within category after local trimmed ICP. Each reference set uses a separately calibrated threshold.}}
\vspace{5mm}

\includegraphics[width=.95\linewidth]{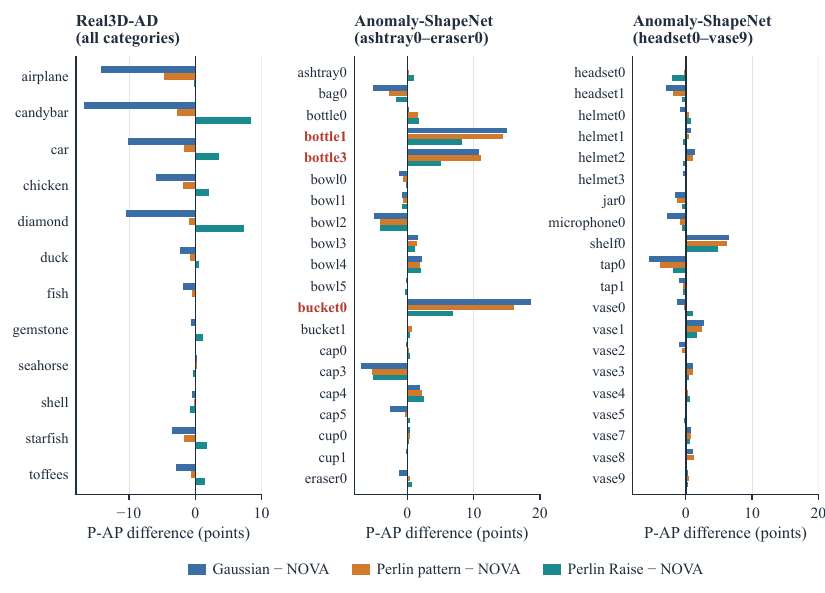}
\caption{\textcolor{black}{P-AP differences from NOVA for all 52 categories, averaged over three head-training seeds. Gaussian and Perlin pattern use NOVA regions and strength; Perlin Raise uses its published settings. The three highlighted Anomaly-ShapeNet categories account for the Perlin Raise gap; the remaining 37 categories have a mean difference of 0.04 points.}}
\end{figure}

\begin{figure}[p]
\centering
\includegraphics[width=\linewidth]{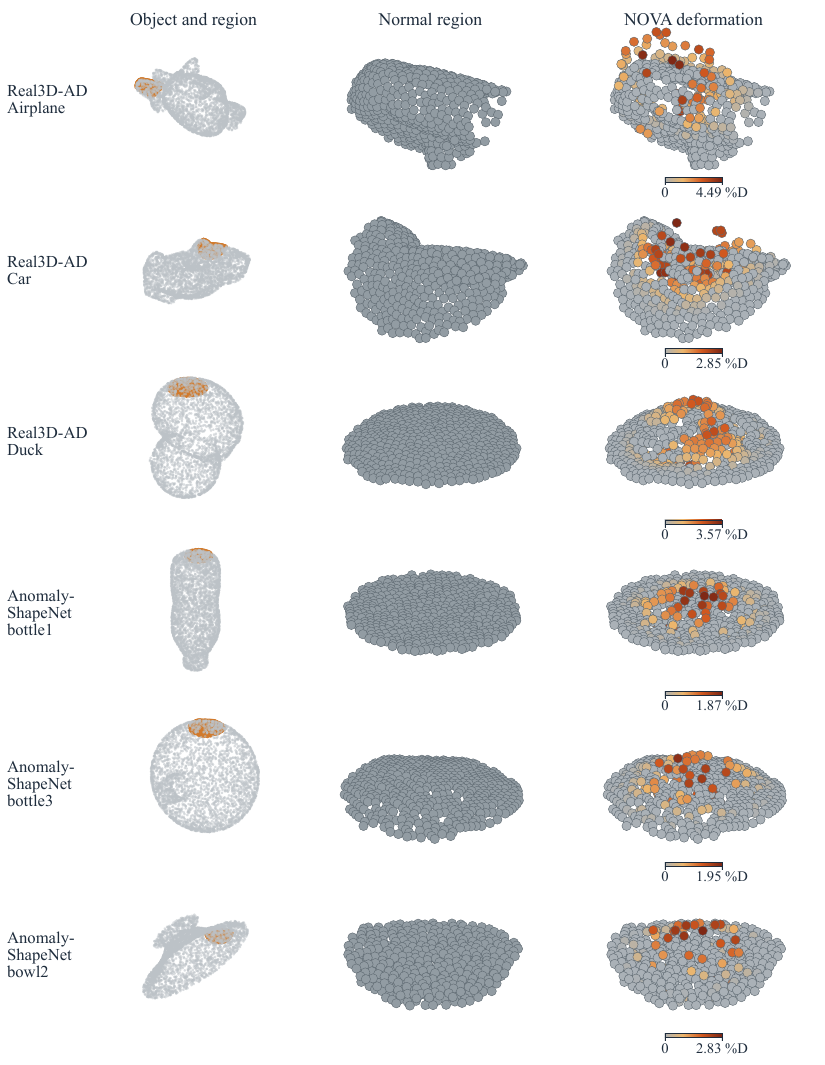}
\caption{\textcolor{black}{Normal and NOVA-deformed regions from three categories of each dataset. Each example shows the region on the full object, the normal region, and the same region after deformation from the same camera; color gives the displacement magnitude.}}
\end{figure}

\begin{figure}[p]
\centering
\includegraphics[width=.96\linewidth]{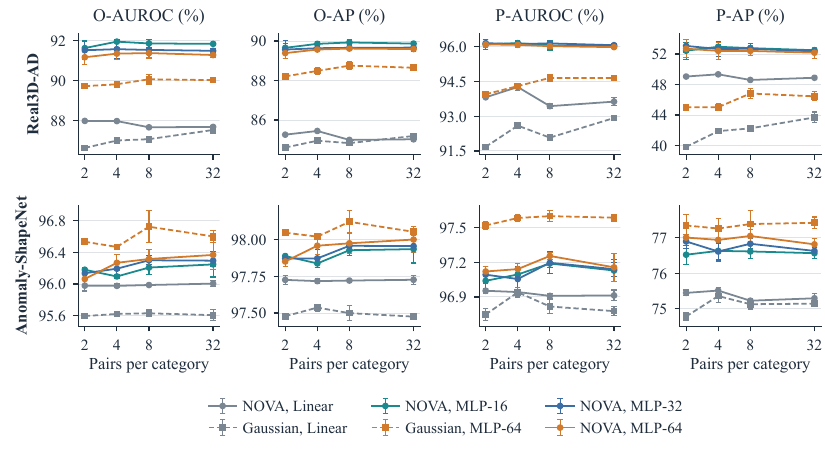}
\caption{\textcolor{black}{Accuracy for all 48 configurations under the same update budget. Solid lines use NOVA and dashed lines use Gaussian patterns; error bars show the standard deviation over three head-training seeds.}}
\vspace{3mm}

\includegraphics[width=.96\linewidth]{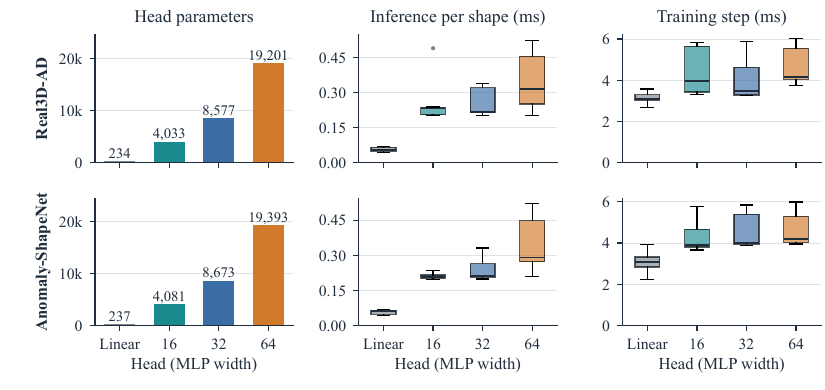}
\caption{\textcolor{black}{Anomaly-scoring-head parameter counts and computation on one A100. Inference uses precomputed features; each training step includes normal, deformed and scan-perturbed samples.}}
\vspace{3mm}

\includegraphics[width=.96\linewidth]{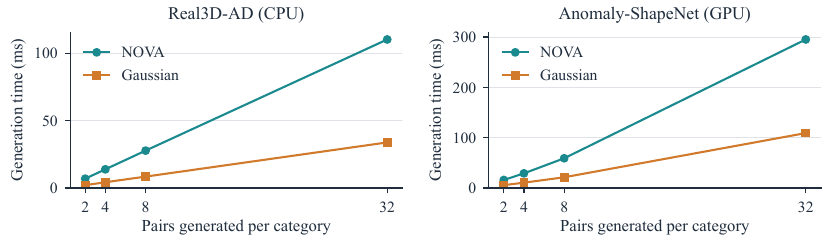}
\caption{\textcolor{black}{Generation time per category after reference differences are prepared, using CPU for Real3D-AD and GPU for Anomaly-ShapeNet. Values average repetitions and then categories.}}
\end{figure}

\clearpage
\endgroup

%% file: sections/appendix_f4_table.tex
{\color{black}\fontsize{8}{9.1}\selectfont
\setlength{\tabcolsep}{5.2pt}
\begin{tabular}{@{}llrrrrrr@{}}
\toprule
Category & Residual & Angle ($^\circ$) & Surface (\%D) & $\Delta$O-AUROC & $\Delta$O-AP & $\Delta$P-AUROC & $\Delta$P-AP \\
\midrule
\multicolumn{8}{@{}l}{\textit{Real3D-AD}} \\
candybar & Cross 3 & 179.98 & 0.31 & $+$2.24 & $+$1.58 & $+$0.52 & $+$0.35 \\
candybar & Repeat 1 & 179.99 & 0.31 & $+$2.28 & $+$1.64 & $+$0.40 & $+$0.60 \\
diamond & Repeat 3 & 179.79 & 0.33 & $-$1.45 & $-$1.46 & $-$0.04 & $-$1.40 \\
toffees & Cross 1 & 179.95 & 0.40 & $-$1.25 & $-$1.37 & $+$0.14 & $-$0.78 \\
toffees & Repeat 1 & 179.94 & 0.40 & $-$2.27 & $-$1.80 & $+$0.17 & $-$0.74 \\
\midrule
\multicolumn{8}{@{}l}{\textit{Anomaly-ShapeNet}} \\
bottle0 & Cross 2 & 170.43 & 0.26 & $+$0.00 & $+$0.00 & $+$0.14 & $+$0.19 \\
bottle0 & Repeat 2 & 179.96 & 0.26 & $+$0.00 & $+$0.00 & $+$0.28 & $+$0.27 \\
bottle1 & Same 1 & 179.65 & 0.28 & $+$0.00 & $+$0.00 & $+$0.07 & $+$0.06 \\
bowl0 & Repeat 1 & 179.02 & 0.39 & $+$0.00 & $+$0.00 & $-$0.00 & $-$0.17 \\
bowl3 & Repeat 1 & 173.79 & 0.41 & $+$0.00 & $+$0.00 & $+$0.41 & $+$0.36 \\
bowl4 & Same 2 & 179.49 & 0.37 & $-$1.85 & $-$0.97 & $+$0.14 & $-$0.30 \\
bucket0 & Repeat 3 & 179.97 & 0.47 & $+$0.95 & $+$0.40 & $-$0.44 & $-$0.68 \\
bucket1 & Same 2 & 180.00 & 0.44 & $-$8.47 & $-$3.98 & $+$0.13 & $-$0.66 \\
eraser0 & Same 2 & 179.99 & 0.28 & $+$0.00 & $+$0.00 & $+$0.09 & $+$0.06 \\
eraser0 & Same 3 & 179.99 & 0.28 & $+$0.00 & $+$0.00 & $+$0.17 & $+$0.36 \\
headset0 & Repeat 2 & 179.92 & 0.26 & $+$0.00 & $+$0.00 & $-$0.44 & $-$3.29 \\
headset0 & Repeat 3 & 179.88 & 0.28 & $+$0.00 & $+$0.00 & $-$0.19 & $-$0.25 \\
headset0 & Same 2 & 179.93 & 0.25 & $+$0.00 & $+$0.00 & $-$0.07 & $-$0.08 \\
microphone0 & Repeat 2 & 179.84 & 0.28 & $+$0.00 & $+$0.00 & $+$0.00 & $-$0.13 \\
microphone0 & Same 1 & 179.89 & 0.28 & $+$0.00 & $+$0.00 & $+$0.09 & $+$0.02 \\
microphone0 & Same 2 & 179.90 & 0.28 & $+$0.00 & $+$0.00 & $+$0.09 & $-$0.01 \\
shelf0 & Repeat 2 & 179.99 & 0.36 & $+$1.55 & $+$1.01 & $-$0.48 & $-$0.13 \\
shelf0 & Same 2 & 179.99 & 0.36 & $-$1.16 & $-$0.54 & $-$0.62 & $-$0.24 \\
shelf0 & Same 3 & 179.95 & 0.34 & $+$0.29 & $+$0.35 & $+$0.17 & $+$0.91 \\
\bottomrule
\end{tabular}}